\documentclass[journal]{IEEEtran}
\ifCLASSINFOpdf
\else
\fi

\usepackage{url}
\usepackage{graphicx}
\usepackage{algorithmic}
\usepackage{subfigure}
\usepackage{amsmath}
\usepackage{bbm}
\usepackage{xcolor}
\usepackage{makecell}
\usepackage{booktabs}
\usepackage{multirow}
\usepackage{balance}
\usepackage{listings}
\usepackage{booktabs}
\usepackage{pifont}
\usepackage{enumitem}
\usepackage[ruled,vlined,linesnumbered]{algorithm2e}
\usepackage{bm}
\usepackage{array}
\usepackage{ragged2e}
\usepackage{tabularray}
\usepackage[normalem]{ulem}
\usepackage{enumitem}
\usepackage{pythonhighlight}
\usepackage[most]{tcolorbox}
\usepackage[table]{xcolor}
\usepackage{soul}

\sethlcolor{lightgray}
\newtcbtheorem[]{cmt}{P.}{
	colbacktitle = black!60!white, colframe = black!60!white,
	colback = black!3!white,
fonttitle=\bfseries\small,
        fontupper = \small,
        right=3pt, left=3pt, top=1pt, bottom=1pt
}{t}

\newtcolorbox{myquote}{
  colback=gray!10,
  colframe=gray!80,
  left=0.6em,
  right=0.6em,
  top=0.3em,
  bottom=0.3em,
  fontupper=\fontsize{8}{9}\selectfont
}

\newcommand{\ie}{\textit{i}.\textit{e}.}
\newcommand{\eg}{\textit{e}.\textit{g}.}

\newcommand{\project}{\texttt{AutoDP}\xspace}
\definecolor{light_blue}{HTML}{f1ffff}

\begin{document}

\title{\project: Automating Model Deployment on Heterogeneous Embedded Devices}

\author{Leming Shen,
Qiang Yang,
Xinyu Huang,
Zijing Ma, 
Yuanqing Zheng, 
Chris Xiaoxuan Lu
\thanks{L. Shen, X. Huang, Z. Ma, and Y. Zheng are with the Department of Computing, The Hong Kong Polytechnic University, Hong Kong SAR, China.
E-mail: leming.shen@connect.polyu.hk, unixy-xinyu.huang@connect.polyu.hk, zijing.ma@connect.polyu.hk, and csyqzheng@comp.polyu.edu.hk.}%
\thanks{Q. Yang is with the Department of Computer Science and Technology,
University of Cambridge, Cambridge, UK.
E-mail: qiang.yang@cl.cam.ac.uk.}
\thanks{C. Lu is with the Department of Computer Science, University College London, UK.
E-mail: xiaoxuan.lu@ucl.ac.uk.}
}

\markboth%
{IEEE TRANSACTIONS ON MOBILE COMPUTING,~Vol.~X, No.~X, September~2026}%
{Shen \MakeLowercase{\textit{et al.}}: \project: Automating Model Deployment on Heterogeneous Embedded Devices}

\maketitle
\begin{abstract}
While deploying open-source AI models on embedded devices, we found that not all operators of the models are fully supported by inference engines on heterogeneous embedded devices. This \textit{model-engine mismatch} issue results in either a substantial performance penalty or additional programming workload. Specifically, model inference needs to either fall back to inefficient CPU runtimes or require manual patches to register necessary yet unsupported operators into inference engines, which is labor-intensive and error-prone. To mitigate this practical issue, we present \project\footnote{The source code is available at \url{https://github.com/lemingshen/AutoDP}.}, which aims to automate the entire embedded model deployment workflow. To this end, \project automatically partitions AI models into operator segments and leverages multiple inference engines to jointly optimize and execute the segments. In particular, \project employs AI agents to analyze operator-engine compatibility and adopts a new \textit{greedy cross-engine inference algorithm} to enable efficient on-device model execution. Extensive experiments show that \project reduces the overall model deployment time by up to 79.3\% compared with manual deployment, meanwhile achieving over 26.6\% shorter inference latency on average. Comprehensive user studies demonstrate \project's robust \textit{generalizability} in deploying diverse user-specified AI models on heterogeneous embedded devices.
\end{abstract}


\section{Introduction}
\label{sec:introduction}

Embedded AI aims to support intelligent computation directly on embedded devices and enable real-time sensing and decision-making while preserving user privacy on local devices \cite{ouyang2023harmony, ouyang2021clusterfl, wang2023protecting, li2023roulette, mhapsekar2024application, li2024distributed, li2021throughput, nan2025robust, gao2021task, shen2026seeing}. 
However, delivering such intelligence is still far from plug-and-play, as deploying AI models across a range of heterogeneous embedded platforms often encounters severe compatibility and performance penalties, impeding AI model deployment for embedded platforms.

\begin{figure}[t]
    \centering
    \includegraphics[width=0.48\textwidth]{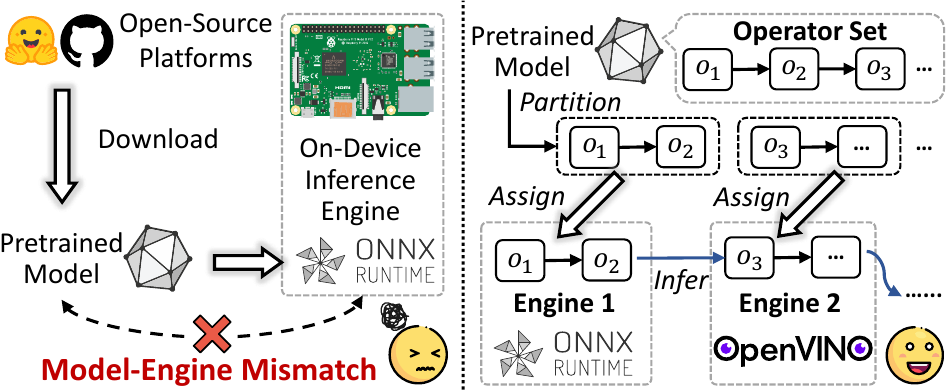}
    \caption{Left: a typical workflow of embedded AI model deployment and the \textit{model-engine mismatch} issue. Right: the high-level idea of \project.}
    \label{fig:model_deployment_workflow}
\end{figure}

As shown in the typical deployment workflow (Fig.~\ref{fig:model_deployment_workflow}), developers first download a pretrained AI model from open-source platforms such as Hugging Face \cite{huggingface}. Then, they need to select and configure an inference engine (serving as middleware between the model and the target embedded device) for on-device execution. In practice, however, many models cannot fully utilize a single inference engine.

The crux of this deployment issue lies in the mismatch between diverse open-source models and heterogeneous inference engines of embedded platforms. 
AI models are composed of multiple operators (\eg, \texttt{Add}, \texttt{Conv}) that perform various computational tasks. 
On the other hand, heterogeneous inference engines are optimized and highly specialized for dedicated operators that best match hardware runtime and on-board accelerators (\eg, GPUs, TPUs) \cite{venieris2023nawq, gao2025optimizing, ling2021rt}, leaving many other essential operators either unsupported or only partially supported.
This \textit{model-engine mismatch} issue leads to sub-optimal performance or even failures during model inference. 

Our preliminary measurement (\S~\ref{sec:2.1}) across 150 randomly sampled open-source models indicates that 38 models (25.3\%) fail to run on a given embedded device due to the mismatch.
Further inspection reveals the mismatch issue arises in diverse forms: 1) Key operators are not fully supported in some engines (\eg, TensorRT \cite{tensorrt} does not support \texttt{Mod}); 
2) Open-source models may adopt customized operators, not supported by any SOTA engines;
3) Diverse engine release versions (with new or deprecated operators) further exacerbate the mismatch. 
Facing this, some developers resort to workarounds such as using general CPU runtimes at the cost of degraded performance (\eg, longer inference latency).
Others may painstakingly register all missing operators into the target engines. While feasible, this approach requires intricate knowledge of model composition  and complex engine specification. 

To lower the barrier of model deployment, we propose \project, an end-to-end system that automates model deployment on heterogeneous embedded devices. As illustrated in Fig.~\ref{fig:model_deployment_workflow}, instead of relying on a single inference engine, 
\project partitions a model into several segments, executes each segment on its most suitable engine, and directs intermediate results across engines. In this way, model operators can be collectively supported by multiple engines for efficient on-device execution. Turning this simple idea into a practical system, however, entails tremendous technical challenges and calls for novel solutions.

\ding{182} Designing a static, one-size-fits-all method to check the compatibility between model operators and inference engines is challenging.
For the same operator, both models and engines have distinct names, making it difficult to parse and compare them.
Moreover, engine-supported operators vary across different versions. As a result, static, traditional rule-based approaches cannot reliably check operator-engine compatibility.
To address this challenge, we develop a new \textit{agent-based operator analyzer} (\S~\ref{sec:operator_analyzer}), which automatically retrieves up-to-date operator knowledge and checks compatibility. 
Our results show that AI agents can effectively reason over the source code of models and engines to judge whether their operators implement equivalent functionalities despite the differences in specific operator names with minimal user feedback \cite{singh2025agentic, shen2025gpiot}. 

\ding{183} The appropriate partition granularity is hard to determine.
Different engines adopt diverse yet incompatible internal optimization techniques. For example, some strategies merge model operators into efficient composite units, while others detect and remove redundant operators based on predefined operator patterns. Partitioning models solely based on operator-engine compatibility can break these optimizable patterns and undermine inference efficiency.
To tackle this practical issue, we design a new \textit{structure-aware pattern detector} (\S~\ref{sec:model_partitioner}) that analyzes the source code of engines to detect optimizable patterns. The detected ones are explicitly preserved as primitive structures for further optimization. 

\ding{184} Randomly assigning model partitions to compatible engines often leads to suboptimal performance, highlighting the need for principled optimization strategies.
Due to the heterogeneity of embedded environments, different engines take varying amounts of time to execute the same operator. For instance, ONNX Runtime \cite{onnxruntime} executes \texttt{Conv} faster but takes a longer time for \texttt{LSTM} compared to OpenVINO \cite{openvino}. Overlooking such discrepancies affects overall inference performance. Moreover, frequent engine switching incurs extra context-switching overhead.
To address this issue, we propose a new \textit{cross-engine inference algorithm} (\S~\ref{sec:inference_algorithm}) that jointly accounts for operator-engine compatibility, engine-specific operator execution time, and engine-switching cost.

We implement and evaluate \project on heterogeneous embedded devices, using 150 randomly sampled models across representative embedded AI tasks (image recognition, speech sentiment analysis, and vision-language understanding).
We compare \project with 5 state-of-the-art (SOTA) inference engines and 15 developers with different expertise and proficiency in AI and embedded deployment.
Extensive experiments show that \project effectively mitigates the \textit{model-engine mismatch}, thereby significantly improving the deployment success rate compared with the best-known baselines.
\project also reduces model deployment time by 79.3\% compared with highly specialized domain experts, who are even allowed to use AI assistants. 
Evaluations show that the cross-engine inference of \project can unleash the power of underlying engines to improve the efficiency of model inference. 
In particular, \project can reduce inference latency by approximately 26.6\% on average compared with SOTA engines with manually registered operators.
Lastly, we evaluate the generalizability of \project in supporting users' diverse requirements on open-source models and embedded platforms. 


In summary, we make the following contributions:

\begin{itemize}[leftmargin=9pt]
    \item We first identify and systematically study the \textit{model-engine mismatch} problem in open-source model deployment on real-world heterogeneous embedded platforms. 
    
    \item We explore a new approach to addressing the model-engine mismatch problem and propose new techniques to ensure smooth, efficient deployment and execution of open-source models with cross-engine optimization. 
    
    \item We conduct comprehensive evaluations, test hundreds of open-source models on multiple inference engines, and share lessons learned that have strong implications for embedded AI application development.
\end{itemize}

\begin{figure}
    \centering
    \subfigure[AI models and operators]{
        \includegraphics[width=0.223\textwidth]{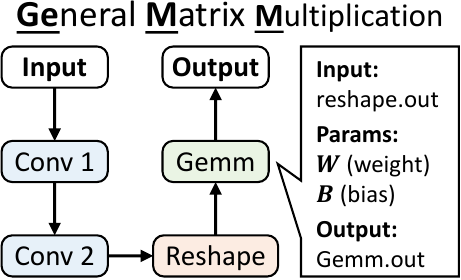}
        \label{fig:portable_model_operator}
    }
    \centering
    \subfigure[Model deployment success rate]{
        \includegraphics[width=0.227\textwidth]{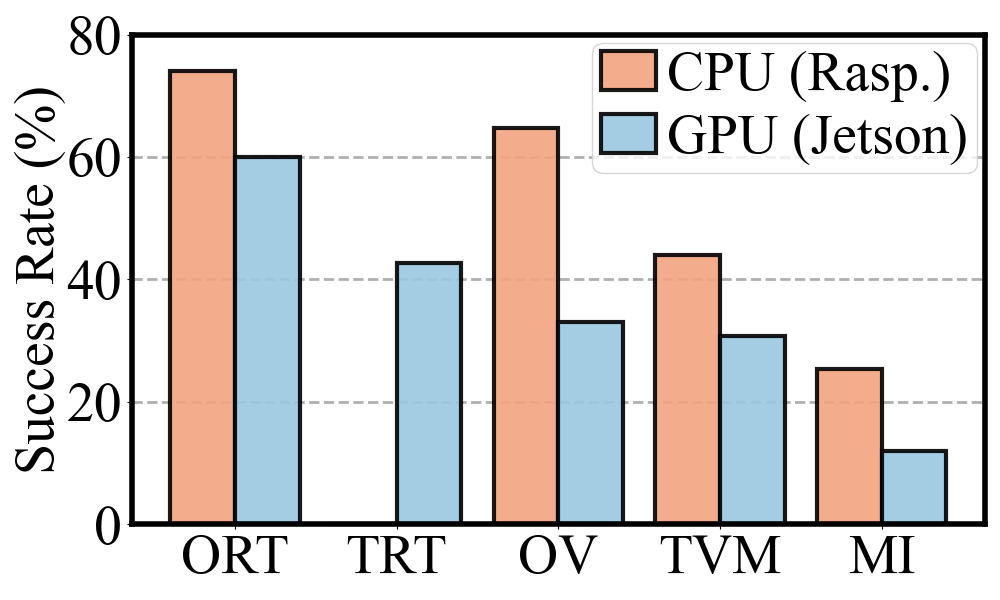}
        \label{fig:deployment_success_rate}
    }
    \caption{(a) The model structure. (b) The model deployment success rate across various types of models and engines (TensorRT does not support CPU mode). (ORT -- ONNX Runtime, TRT -- TensorRT, OV -- OpenVINO, MI -- MILR)}
\end{figure}

\section{Background \& Motivation}

\subsection{Embedded Model Deployment}
To understand how AI models are deployed and executed on embedded devices, we construct a model comprising two CNN layers and one fully connected layer for image classification. 

As illustrated in Fig.~\ref{fig:portable_model_operator}, the model is represented as a computation graph\footnote{Computation graphs of existing open-source AI models are commonly serialized into various model formats such as PyTorch \cite{paszke2019pytorch} and ONNX \cite{onnx}.}, where nodes correspond to operators performing specific computational functions, and edges denote data dependencies that define the flow of data between operators. For instance, the General Matrix Multiplication (\texttt{Gemm}) operator receives the output of the preceding operator, performs matrix multiplication, and produces a new output. During inference, an input image traverses this graph through a series of sequential or parallel operators, ultimately generating the final output, \ie, the predicted image class.

To deploy the model on an embedded device, developers typically select a suitable inference engine (\eg, ONNX Runtime \cite{onnxruntime}) to run it. Inference engines parse the computation graph, assign optimized kernel implementations for each operator, schedule their execution, and manage memory and data flow at runtime. As such, serving as model accelerators, they provide hardware-aware, runtime-optimized execution that reduces latency, memory usage, and energy consumption.

\subsection{Model-Engine Mismatch}
\label{sec:2.1}
\begin{figure}[t]
    \centering
    \includegraphics[width=0.48\textwidth]{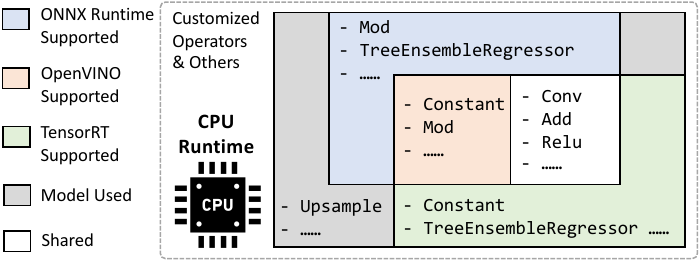}
    \caption{The mismatch between AI models and engines.}
    \label{fig:model_engine_mismatch}
\end{figure}

In practice, however, deploying models on heterogeneous embedded devices often falls short of expectations. We find that many models cannot be successfully executed by a single engine. The culprit is \textit{model-engine mismatch}. As illustrated in (Fig.~\ref{fig:model_engine_mismatch}), some operators used in an AI model (\eg, \texttt{Mod}) may not be fully supported by an engine (\eg, TensorRT). 
To investigate this issue, we conduct a preliminary study analyzing various models and engines.

\noindent\textbf{Model \& Engine.}
We first download 150 open-source models from Hugging Face, spanning distinct architectures, inference tasks, and model sizes, as detailed in Table~\ref{tab:model_information}. 
Furthermore, we select five SOTA inference engines: ONNX Runtime \cite{onnxruntime}, TensorRT \cite{tensorrt}, OpenVINO \cite{openvino}, TVM \cite{chen2018tvm}, and MLIR \cite{jin2020compiling}.

\noindent\textbf{Model Deployment \& Result Analysis.}
For fair comparison and illustration purposes, all models are deployed on two embedded devices with distinct runtimes: a Raspberry Pi (CPU) and a Jetson Nano (GPU). We utilize the five inference engines for model execution and record their deployment success rates. As shown in Fig.~\ref{fig:deployment_success_rate}, all engines achieve success rates below 80\% in both CPU and GPU inference modes, indicating that at least 30 out of the 150 models fail to execute. Moreover, the GPU mode exhibits a lower success rate than the CPU mode. Further examination of the failed cases reveals the mismatch problem in three critical aspects:

\begin{itemize}[leftmargin=9pt]
    \item \textbf{Unsupported Operators.} 38\% of the failed models contain some operators that cannot be computed by a single engine. For instance, the Reformer model \cite{kitaev2020reformer} adopts a \texttt{Mod} operator, which is not supported by TensorRT but supported by ONNX Runtime.
    \item \textbf{Developer-Customized Operators.} 62\% of the failed models (\eg, Deformable DETR \cite{zhu2020deformable}, BigVGAN \cite{lee2022bigvgan}) employ several developer-customized operators, which are inherently incompatible with all the selected inference engines.
    \item \textbf{Harsh Software Dependencies.} Nearly 80\% of the above cases are caused by heterogeneous runtimes. Specifically, different devices support distinct engine versions, which may introduce new operators or deprecate existing ones \cite{new_operator}. Such heterogeneity further aggravates the \textit{model-engine mismatch} issue across diverse devices and engines.
\end{itemize}

\noindent To tackle these issues, developers have to manually write additional code to explicitly register unsupported or customized operators into specific engines. Otherwise, they have to resort to less efficient fallback environments (\eg, CPU). These processes are highly labor-intensive and error-prone, demanding specialized domain expertise and substantial human effort.

\subsection{\project \& Motivation}
The findings from our preliminary study motivate the development of a more efficient approach for embedded model deployment. We propose \project to mitigate the \textit{model-engine mismatch} and lower the expertise barrier to deploying AI models on heterogeneous embedded devices. Specifically, given an AI model, \project partitions it into multiple segments, each can be executed by a compatible engine. The model's operators can thus be collectively supported by the union of multiple engines. By organically scheduling the execution of model partitions and their corresponding engines, \project enables effective and efficient deployment of various AI models on heterogeneous embedded devices. To realize this vision, we address three unique technical challenges and design three novel solutions accordingly, as detailed in \S~\ref{sec:system_design}.

\begin{table}[t]
\caption{Detailed information of the 150 downloaded models.}
\label{tab:model_information}
\scriptsize
\begin{tabular}{ll}
\toprule[1pt]
\textbf{Types}  &   \textbf{Statistics} \\
\toprule[1pt]
\rowcolor{light_blue}
\makecell[l]{\textbf{Model}\\\textbf{Architecture}} & \makecell[l]{Feedforward Networks (6.7\%), CNN (13.3\%), RNN (6.7\%),\\Transformer (20\%), Hybrid (53.3\%)} \\
\makecell[l]{\textbf{Inference}\\\textbf{Task}}     & \makecell[l]{Natural Language Processing (30\%), Computer Vision\\(30\%), Multimodal Application (40\%)}     \\
\rowcolor{light_blue}
\textbf{Model Size}         & 0$\sim$1B (66.7\%), 1B$\sim$6B (16.7\%), 6B$\sim$12B (10\%), \textgreater{}12B (6.7\%)     \\
\makecell[l]{\textbf{Customized}\\\textbf{Operators}} & Contain (21.3\%), Does not contain (78.7\%)\\
\bottomrule[1pt]
\end{tabular}
\end{table}

\section{System Design}
\label{sec:system_design}

\begin{figure*}[t]
    \centering
    \includegraphics[width=0.95\textwidth]{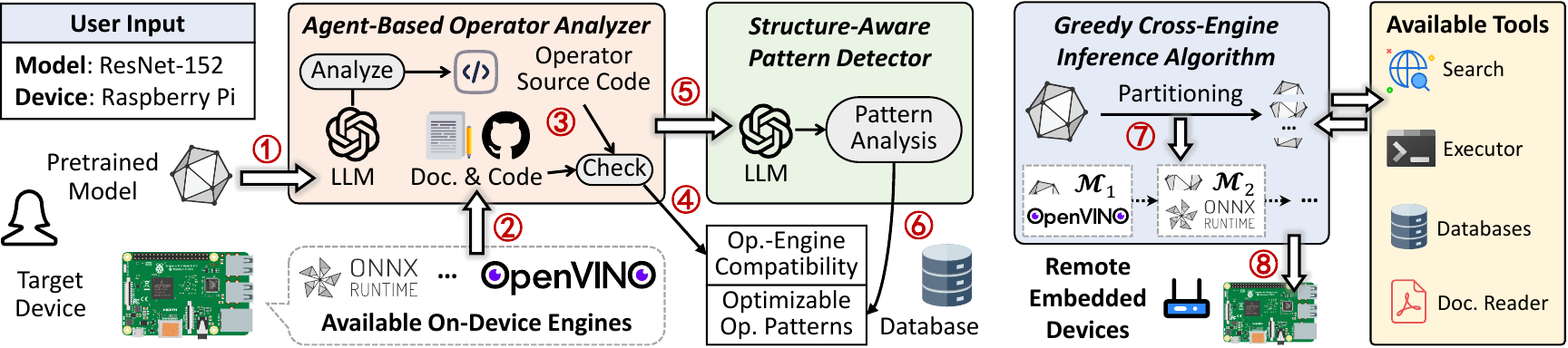}
    \caption{The system overview and workflow of \project.}
    \label{fig:system_overview}
\end{figure*}

\noindent\textbf{System Overview.}
As illustrated in the workflow of \project (Fig.~\ref{fig:system_overview}), 
as an input, a user only needs to specify a target embedded device and provide an open-source model to be deployed on the target device  
(\ding{182}). Given the input, \project automates the model deployment to the target device (\ding{189}). 

Specifically, \project involves multiple key technical components. 
The \textit{agent-based operator analyzer} (\S~\ref{sec:operator_analyzer}) first retrieves the official documentation and source of the on-device inference engines (\ding{183}). 
The analyzer then checks the compatibility between each operator in the model and the engine-supported operators (\ding{184}).
Meanwhile, the operator-engine compatibility information is stored in a continuously updated database (\ding{185}).
Subsequently, for each inference engine, the \textit{structure-aware pattern detector} (\S~\ref{sec:model_partitioner}) interprets its documentation to identify optimizable operator patterns (\ding{186}) and records the corresponding set of optimizable patterns residing in the model (\ding{187}).
Finally, the \textit{greedy cross-engine inference algorithm} (\S~\ref{sec:inference_algorithm}) partitions the model into multiple segments (\ding{188}) by greedily considering operator-engine compatibility, optimizable patterns, and engine-switching overhead. The model partitions are then alternately executed across different inference engines (\ding{189}). Note that to avoid unreliable LLM outputs, we incorporate Reflexion \cite{shinn2023reflexion} to automatically detect and correct improper outputs.

\project has the following prerequisites: 
\begin{itemize}[leftmargin=9pt]
    \item \project runs on an edge server and connects target devices for control.
    \item Target devices are installed with multiple inference engines.
    \item Model inference and evaluation are performed entirely on target devices to preserve data privacy.
    \item We focus on model deployment and assume user-provided models can be accommodated by resource-constrained target devices.
    \item We provide several readily available tools for AI agents such as a document loader, a web search engine, a vector database, and a program interpreter in a sandbox.
\end{itemize}

\noindent\textbf{Remarks.} The operator analyzer and pattern detector employ an AI agent to dynamically retrieve up-to-date online information and maintain a continuously updated database, thereby significantly reducing human effort and expertise requirements. Note that the knowledge retrieval and database updating can be offline processed.

\subsection{Problem Formulation}
We formulate the problem of model partitioning and execution via multiple inference engines for various embedded AI applications.

\noindent\textbf{Definitions.}
An AI model $\mathcal{M}$ is represented as a directed acyclic graph (Fig.~\ref{fig:portable_model_operator}), $G=(V,E)$, containing a set of vertices $V$ and edges $E$. Each vertex corresponds to an operator $o_i$ that performs a specific computation task, such as addition or matrix multiplication. Each edge denotes the data dependency and flow between operators, defining how outputs of one node serve as inputs to another during model execution. As such, the model can be expressed as:
\begin{equation}
    \mathcal{M}\sim G=(V,E), \quad V=\{o_1,o_2,\cdots, o_n\},\quad E^{n\times n}\subseteq V\times V
\end{equation}
where $E^{n\times n}$ can be regarded as a binary-valued adjacency matrix, where $E(i,j)=1$ indicates that $o_j$ takes the output of $o_i$ as its input.

\noindent\textbf{Problem Formulation.}
Given a user-specified pretrained model, $\mathcal{M}$, and a list of on-device inference engines, $\mathcal{E}=\{e_1, e_2, \cdots, e_m\}$, running on the target embedded device, \project aims to partition the model into multiple segments, $\{\mathcal{M}_1, \mathcal{M}_2, \cdots\}$, each can be successfully executed by an inference engine, $e_j$. Our goal is to find such a partition method, $P$, meanwhile achieving minimal model inference latency. The problem can be expressed as:
\begin{equation}
\label{eq:problem_statement}
    \begin{array}{l}
        P=\text{minimize}\quad\text{inference latency}\\
        \text{s.t.}\quad
        \begin{array}{l}
            \mathcal{M}\stackrel{P}{\longrightarrow}\{\mathcal{M}_1, \mathcal{M}_2, \cdots\}, \quad \mathcal{M}_j\sim G_j=(V_j,E_j) \\
            V = \bigcup{V_j}, \quad E=\bigcup{E_j}\\
            \exists e_j\in\mathcal{E}:\  V_j=\{o_1^j,o_2^j, \cdots\}\subseteq \mathcal{O}_{e_j}\\
            \mathcal{O}_{e_j}=\{o_1^{e_j}, o_2^{e_j}, \cdots\}
        \end{array}
    \end{array}
\end{equation}
where all operators $V_j$ of the $j$-the model partition $\mathcal{M}_j$ are fully compatible with an on-device inference engine, $e_j$, whose supported operators are $\mathcal{O}_{e_j}$. As such, the on-device model inference process can be viewed as alternately using these engines to deliver intermediate outputs and execute each model partition sequentially:
\begin{equation}
    \textbf{Output} = e_1(\mathcal{M}_1(\textbf{Input}))\rightarrow e_2(\mathcal{M}_2(\cdot))\rightarrow\cdots
\end{equation}

\subsection{Agent-Based Operator Analyzer}
\label{sec:operator_analyzer}
Based on the user-provided AI model, this module checks the compatibility between each operator in the model and the inference engines running on the target embedded device.

Intuitively, we can construct a compatibility mapping table that associates each operator in the model with its supported engines. 
However, delving deeper into various model operators and engines, \textit{we find that the mapping space is extremely large, making it impractical to rely on manual or rule-based scripts:}

\begin{itemize}[leftmargin=9pt]
    \item \textit{Diverse names.} The same operator can have different names across both AI models and engines. For example, a 2D convolution operator is named \texttt{Conv2d} in PyTorch models, whereas OpenVINO names it \texttt{aten::conv2d}. Moreover, certain engines even define multiple distinct operators to handle different input conditions (\eg, \texttt{Conv} and \texttt{ConvInteger} in ONNX Runtime \cite{onnxruntime}). 
    \item \textit{Varying engine versions.} Due to heterogeneous software dependencies and runtimes, embedded devices often host inference engines of different versions, which further exacerbate the heterogeneity of their supported operators.
\end{itemize}

\noindent Therefore, we conduct an in-depth analysis of the source code of AI models and inference engines to compare their underlying execution logic for compatibility check.

\noindent\textbf{Solution.}
Manual code analysis demands substantial domain expertise, making it labor-intensive and error-prone.
To tackle this problem, we propose an \textit{agent-based operator analyzer} for code analysis and compatibility check.

\noindent\textbf{Information Retrieval with Maintenance.}
We first instruct the agent-based operator analyzer to retrieve the source code of various model operators and inference engines from their official online documentation and GitHub repositories. The retrieved knowledge is further stored in a local database that will be dynamically maintained regularly.


For each on-device engine, we first instruct the agent to retrieve its source code and identify a list of supported operators. For each operator, the agent is instructed to extract the operator description from the engine's official documentation.
Next, the agent is instructed (\hl{P.1}) to locate and extract the corresponding implementation code segment. Finally, we instruct the agent to organize all collected information into four structured operator attributes, including the operator name, functionality description, I/O specifications, and implementation code. Mathematically, given an engine $e_j$, the extracted information of its supported operator list $\mathcal{O}_{e_j}$ is:
\begin{equation}
    \mathcal{O}_{e_j}=\{o_1^j, o_2^j, \cdots\},\quad o_i^j=\langle\text{name},\text{functionality},\text{IO}, \text{code}\rangle
\end{equation}
These operator attributes are stored in a local database $\mathcal{D}$ for further analysis, serving as the context knowledge of operators:
\begin{equation}
    \begin{array}{l}
        \mathcal{D}=\{\mathcal{O}_{e_1},\mathcal{O}_{e_2},\cdots\}\\
    \end{array}
\end{equation}

\begin{cmt}{Operator Implementation Code Extraction (simplified)}{}
You are a \textbf{code analyzer} specialized in understanding inference engines (\eg, OpenVINO). Your task is to locate and extract the implementation code segment corresponding to a given operator.\\
\vspace{-8pt}
\raisebox{2ex}{\rule{0.7\textwidth}{0.5pt}}\\
\textbf{Objectives}: \\
1. Search the repository and locate the exact file and function.\\
2. Extract the relevant code segment that includes:\\
   $\bullet$ The operator class or kernel definition.\\
   $\bullet$ Its core compute function or forward implementation.\\
   $\bullet$ I/O data types, dimensions, and semantics of the operator.\\
   $\bullet$ Key attributes or macros that link to the operator name.\\
3. Summarize, format, and output only the extracted code segment.
\vspace{-8pt}
\raisebox{2ex}{\rule{0.7\textwidth}{0.5pt}}\\
\textbf{Inference Engine}: \hl{\{...\}}; \textbf{Repository URL}: \hl{\{...\}}; \textbf{Operator Name}: \hl{\{...\}}
\end{cmt}


\noindent\textbf{Compatibility Check via Code Analysis.}
Given the knowledge base, we then check the compatibility between each model operator and the engine-supported operators by analyzing their source code\footnote{For closed-source engines, we only analyze their documentation.}. If an engine-supported operator implements the same functionality as the one in the model, it is then marked as compatible with that engine.
Unlike existing works \cite{sun2023abstract} that examine syntax trees or generate unit test cases for code analysis, we consider two unique aspects (\hl{P.2}):

\begin{itemize}[leftmargin=9pt]
    \item \textit{Functionality.} They must implement the same computational functionality. For instance, the \texttt{Conv2d} operator in a PyTorch model fits OpenVINO, as it supports an operator that performs the same 2D convolution computation.
    \item \textit{I/O Match.} They must have identical I/O dimensionalities and data types. For example, if a quantized model accepts integer inputs, the corresponding engine-supported operator should also support integer computation (\eg, \texttt{ConvInteger} in ONNX Runtime).
\end{itemize}

\begin{figure}[t]
    \centering
    \subfigure[Inference latency]{
        \includegraphics[width=0.225\textwidth]{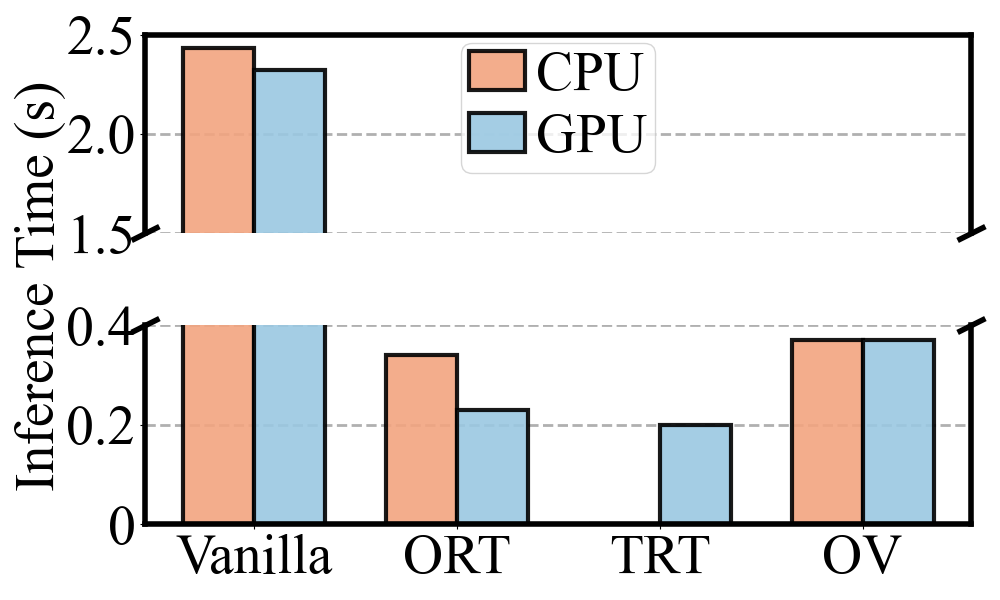}
        \label{fig:problem2_performance}
    }
    \centering
    \subfigure[An example of operator merging]{
        \includegraphics[width=0.225\textwidth]{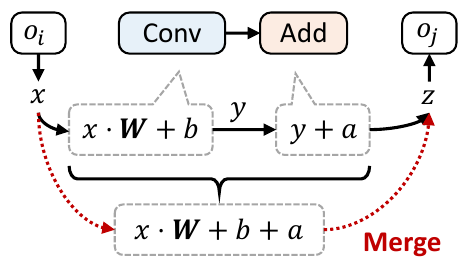}
        \label{fig:problem2_reason}
    }
    \caption{(a) The vanilla partitioning method results in much longer inference time (ORT -- ONNX Runtime, TRT -- TensorRT, OV -- OpenVINO); (b) An example of operator optimization: merging the \texttt{Conv} and the \texttt{Add} operator.}
    \label{fig:problem2}
\end{figure}

\noindent If at least one engine-supported operator satisfies the above judgment rules, the operator $o_i$ in the pretrained model is marked as compatible with the current inference engine $e_j$. Such an agent-based judgment process can be expressed as:
\begin{equation}
    \begin{array}{l}
        \mathcal{C}_i^j=C(o_i, o_1^{e_j})\lor C(o_i, o_2^{e_j}) \lor \cdots,\quad \forall o_\cdot^{e_j}\in\mathcal{O}_{e_j} \\
        C(o_i, o_1^{e_j})=\mathcal{L}(o_i, \langle\text{name},\text{functionality},\text{IO}, \text{code}\rangle\;\vert\;\text{P.2}) 
    \end{array}
\end{equation}
where $\mathcal{C}_i^j = 1$ means that $o_i$ is supported by $e_j$. $\mathcal{L}$ is the LLM based on \hl{P.2}.
By traversing all operators in the model $\mathcal{M}$, we obtain a list of supported engines for each operator:
\begin{equation}
    \mathcal{M}\sim\{o_1,o_2, \cdots\}, \quad o_i\sim[\mathcal{C}_i^1, \mathcal{C}_i^2, \cdots]
\end{equation}
The list of supported engines for each operator is stored in the database for efficient reuse and timely updates. Note that we instruct the agent to generate programs to register developer-customized operators into on-device inference engines.

\begin{cmt}{Compatibility Check Prompt (simplified)}{}
You are a \textbf{code auditor} specialized in inference engines. Your goal is to determine if an operator from a model is compatible with an engine-supported one by analyzing their source code.\\
\vspace{-8pt}
\raisebox{2ex}{\rule{0.7\textwidth}{0.5pt}}\\
\textbf{Objectives}: \\
1. Understand operator functionality\\
   * Determine what computational operation they perform.\\
   * Compare their math formulations, core loops, or library calls.\\
   * Confirm if both operators have the same computational tasks.\\
2. Analyze I/O specifications\\
   * Extract the list of input and output tensors.\\
   * Record each tensor's \textbf{dimensionality}, \textbf{data type}, and \textbf{role}.\\
   * Identify and note any mismatch.\\
3. If both the computational functionality and I/O specifications match, only output "yes"; otherwise, only output "no".\\
\vspace{-8pt}
\raisebox{2ex}{\rule{0.7\textwidth}{0.5pt}}\\
\textbf{Model operator}: \hl{\{...\}}; \textbf{Engine-supported operator}: \hl{\{...\}}
\end{cmt}

\noindent\textbf{Remarks.}
\project exploits agents to thoroughly excavate the underlying execution logic of operators via code analysis. Thus, the cumbersome process of operator analysis and compatibility check can be delegated to the automated, knowledge-armed agent without user intervention. Additionally, the agent is periodically triggered to re-retrieve up-to-date knowledge and refresh the database.

\subsection{Structure-Aware Pattern Detector}
\label{sec:model_partitioner}
With the compatibility information, one straightforward approach is to partition the model into segments, each fully supported by a single engine for inference. However, we find that this approach often leads to increased inference latency.

We deploy Deformable DETR \cite{zhu2020deformable} (hybrid architecture) on a Jetson Nano board (GPU runtime) and a Raspberry Pi (CPU runtime). We record the inference time under two settings: 1) using the vanilla partitioning approach described above, and 2) manually registering all model operators into three SOTA engines (ONNX Runtime, TensorRT, and OpenVINO). 
As shown in Fig.~\ref{fig:problem2_performance}, the vanilla method takes much longer to infer. 
A deeper examination of the model partitions and their corresponding engines reveals that the vanilla partitioning method overlooks a critical factor: \textit{optimizable operator patterns}. 
Typically, engines employ two optimization strategies: merging consecutive operators and removing redundant ones based on predefined patterns. For instance, in Fig.~\ref{fig:problem2_reason}, ONNX Runtime fuses the \texttt{Conv} and \texttt{Add} operators by folding the \texttt{Add} operator as the bias of the \texttt{Conv} operator \cite{onnxruntime_fusion}.
Therefore, partitioning AI models solely based on operator-engine compatibility may break the optimizable patterns.

\noindent\textbf{Solution.}
We propose a new two-stage \textit{structure-aware pattern detection} method, which keeps optimizable patterns intact to facilitate more efficient model execution.

\noindent\textbf{Pattern Mining.}
The detector analyzes the source code of each on-device engine to extract and record its internal optimizable patterns.
For each on-device engine $e_j$, the detector first parses its documentation to identify a list of internal optimizable patterns. Next, it is instructed to locate the source code of each pattern in the list:
\begin{equation}
    \mathcal{P}_j=\{p_1^j, p_2^j, \cdots\},\quad p_r^j=\langle\mathcal{O}_r^j, c_r^j\rangle,\quad \mathcal{O}_r^j=\{o_1^j, o_2^j, \cdots\}
\end{equation}
where $\mathcal{P}_j$ is the identified pattern list of $e_j$, $\mathcal{O}_r^j$ is the $r$-th optimizable pattern, and $c_r^i$ is its implementation code.

\begin{figure}[t]
    \centering
    \subfigure[Inference latency]{
        \includegraphics[width=0.225\textwidth]{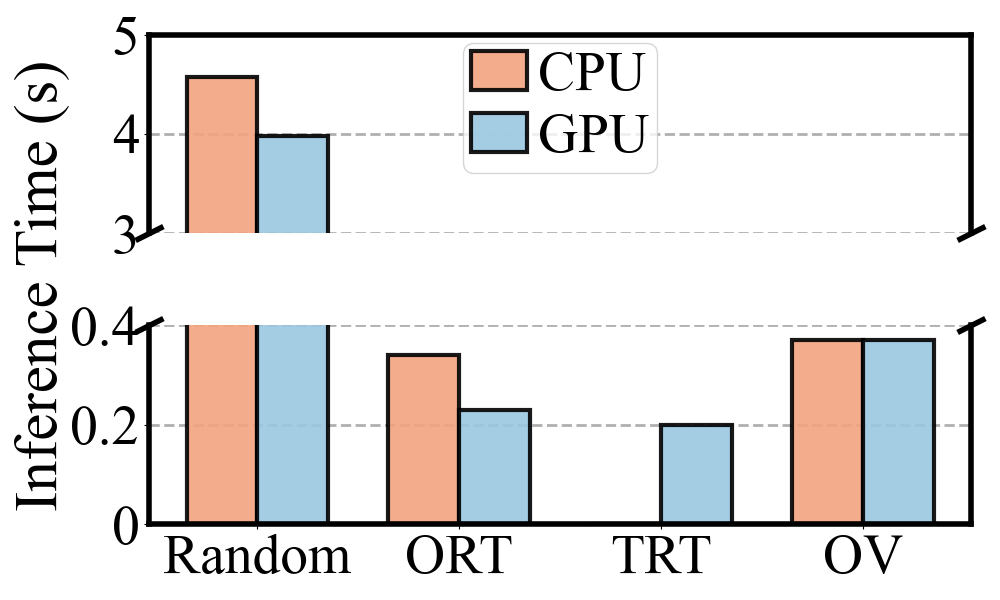}
        \label{fig:problem3_performance}
    }
    \centering
    \subfigure[Execution time]{
        \includegraphics[width=0.225\textwidth]{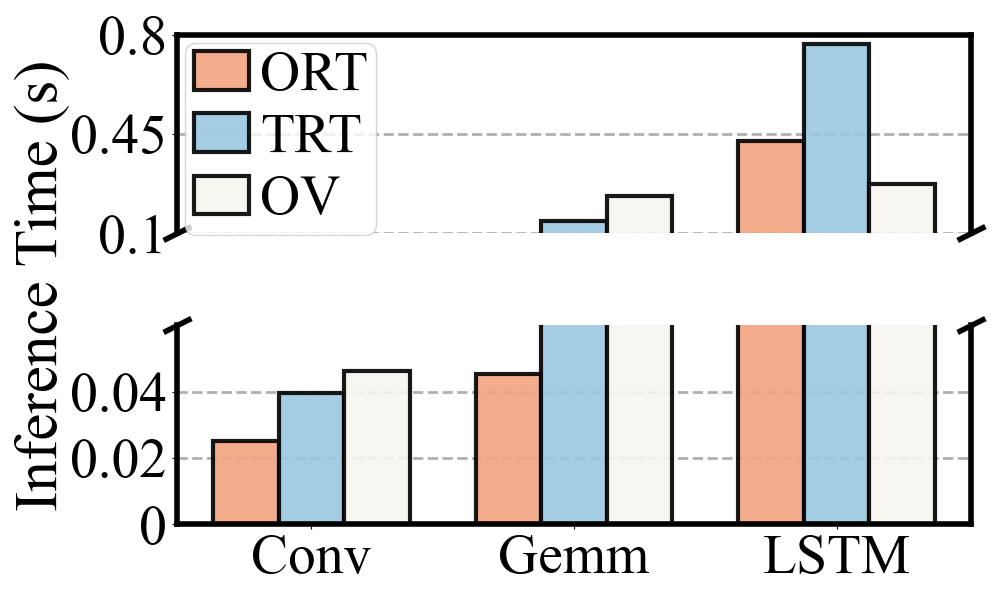}
        \label{fig:problem3_reason}
    }
    \caption{(a) Inference latency when randomly assigning compatible engines; (b) The three engines require distinct execution times for the three common operators (Gemm -- general matrix multiplication).}
    \label{fig:problem3}
\end{figure}

\noindent\textbf{Model Reorganization.}
We then execute the extracted code $c_r^i$ to reorganize the model based on optimizable patterns. However, these code snippets are not directly executable, as they typically depend on environment-specific dependencies. To tackle this issue, we instruct (\hl{P.3}) the detector to rewrite the code, separating engine-specific details from optimization logic. Then, we clone the model into multiple copies, each corresponding to an on-device engine. The detector then reorganizes each copy by merging consecutive operators or removing redundant ones by executing the rewritten code. The model reorganization process is expressed as:
\begin{equation}
    \begin{array}{l}
        \mathcal{M}\xrightarrow[]{\text{reorganize}}\{m_1,m_2,\cdots, m_k\},\\
        m_j\sim\{o_1^j, \cdots, \{o_r^j, o_{r+1}^j, \cdots\}\xrightarrow[]{\text{merge}}o_{\hat{r}}^j, \cdots\}
    \end{array}
\end{equation}
where $\mathcal{M}$ is the model, $k$ is the number of on-device engines, and $m_j$ is the $j$-th reorganized model. These patterns and the reorganized model are further used as constraints in \S~\ref{sec:inference_algorithm}.

\begin{cmt}{Code Rewriting Prompt (simplified)}{}
Given a code snippet for operator-level optimization used by an engine, you need to rewrite this snippet so that it becomes a standalone function that can be directly applied to a model.\\
\vspace{-8pt}
\raisebox{2ex}{\rule{0.7\textwidth}{0.5pt}}\\
\textbf{Rules}:
1. Abstract away engine-specific dependencies\\
   * Remove references to build environment-specific libraries.\\
   * Replace engine API calls with generic tensor/graph operations.\\
2. Preserve optimization semantics\\
   * Maintain the same transformation (\eg, Conv+Add$\rightarrow$Conv)\\
3. Code should be organized in a structured function\\
   * Input: a graph representation of the model.\\
   * Output: a modified graph with the optimization applied.\\
\vspace{-8pt}
\raisebox{2ex}{\rule{0.7\textwidth}{0.5pt}}\\
\textbf{Raw code segment}: \hl{\{...\}}; \textbf{Optimizable pattern}: \hl{\{...\}}.
\end{cmt}

\subsection{Greedy Cross-Engine Inference Algorithm}
\label{sec:inference_algorithm}

Based on the compatibility information and reorganized models, we need to partition the model and perform cross-engine inference.
An intuitive method is randomly selecting a compatible engine for each operator. Yet, it often results in increased inference time. Following the same settings in \S~\ref{sec:operator_analyzer}, we measure inference time in two cases: 1) randomly selecting a compatible engine for each operator and 2) using a single engine by manually registering all operators. As shown in Fig.~\ref{fig:problem3_performance}, random selection leads to much longer inference times. A deeper inspection reveals two critical factors:

\begin{figure}[t]
    \centering
    \includegraphics[width=0.38\textwidth]{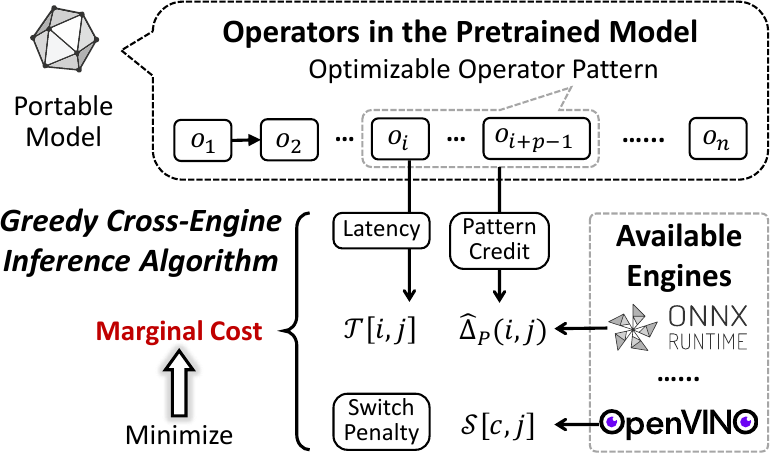}
    \caption{The \textit{greedy cross-engine inference algorithm}.}
    \label{fig:solution3}
\end{figure}

\begin{itemize}[leftmargin=9pt]
    \item Even for the same operator, the computation times are distinct. Fig.~\ref{fig:problem3_reason} shows the execution time of 3 SOTA engines across three common operators. We see that OpenVINO executes \texttt{LSTM} more efficiently, while ONNX Runtime computes \texttt{Conv} faster. Thus, even for a single operator, engines exhibit significant performance variations, let alone when existing models contain hundreds of such basic operators.
    \item Random engine selection inevitably causes frequent context switching, \ie, transferring intermediate outputs from one engine to the next each time a new engine is selected. The switching overhead further exacerbates inference time.
\end{itemize}

\noindent\textbf{Solution.}
To tackle the above issues, we could intuitively search all possible combinations of model partitions and engines. However, this method is prohibitively expensive and time-consuming. 
Instead, we propose a \textit{greedy cross-engine inference algorithm} (Fig.~\ref{fig:solution3}).
The core idea is to sequentially assign each operator to the engine that both supports it and maximizes optimization benefits while minimizing engine-switching overhead. To prevent being trapped in local optima, we adopt a \textit{bounded backtracking} mechanism that reverts to the previous state if the current selected engine causes a longer inference time. By jointly considering \textit{operator-engine compatibility}, \textit{optimizable operator patterns}, and \textit{context switching costs} at each step, we can incrementally make locally optimal decisions and progressively converge. 
This greedy algorithm converges fast in practice while keeping computational complexity tractable, as discussed in complexity analysis later.

\noindent\textbf{Definitions \& Initialization.}
We begin by introducing relevant notations and their definitions. The pretrained model $\mathcal{M}$ is composed of a list of operators $\{o_1,o_2,\cdots, o_n\}$. The target embedded device has $k$ on-device inference engines $\{e_1,e_2,\cdots,e_k\}$. The operator-engine compatibility matrix is $\mathcal{C}^{n\times k}$, where $\mathcal{C}[i,j]=1$ means the operator $o_i$ is supported by engine $e_j$. After model reorganization, we obtain $k$ reorganized models $\{m_1, m_2, \cdots, m_k\}$ that contain $k$ sets of engine-specific optimizable operator patterns. We leverage nn-Meter \cite{zhang2021nn} to profile the execution time $\mathcal{T}^{n\times k}$ of each operator in the pretrained model, as well as the engine switching time $\mathcal{S}^{k\times k}$.

\noindent\textbf{Consider Optimizable Patterns.}
We first quantify the benefits of preserving each engine-specific optimizable pattern. Specifically, For an optimizable pattern $\{o_i^j, o_{i+1}^j,\cdots, o_{i+p-1}^j\}$ in $m_j$ corresponding to engine $e_j$, we first define a small lookahead window $w$ that, at operator index $i$, returns the set of patterns that complete within $[i,i+w-1]$ if they are all kept on $e_j$. The pattern saving credit $\Delta(p,j)$ is then defined as the time saved by executing the optimized operators compared with executing these operators sequentially. This process can be expressed as:
\begin{equation}
\begin{array}{l}
    \displaystyle \text{completions}_j(i,w)\subseteq\{o_i^j, o_{i+1}^j,\cdots, o_{i+p-1}^j\} \\
    \displaystyle \Delta(p,j)=\sum_{r=i}^{i+p-1}{\mathcal{T}_r^j}-\mathcal{T}_{\hat{r}}
\end{array} 
\end{equation}
where $\mathcal{T}_{\hat{r}}$ is the execution time of the optimized operator. 

\noindent\textbf{Consider Context Switching}.
A discounted pattern credit is further created to estimate the benefit when assigning $o_i$ to $e_j$:
\begin{equation}
    \begin{array}{l}
        \displaystyle \hat{\Delta}_P(i,j)=\sum_{p\in\text{completions}_j(i,w)}{\gamma(p,i,j)\cdot\Delta(p,j)}\\
        \displaystyle \gamma(p,i,j)=\left\{\begin{array}{ll}
            \displaystyle\prod_{t=i}^{i+p-1}{\cdot\exp(-\alpha\cdot\hat{X}(p,i,j))}, & \forall t, \mathcal{C}[t,j]=1\\
            \displaystyle 0, & \text{otherwise}
        \end{array}\right.
    \end{array}
\end{equation}
where $\gamma(p,i,j)$ is the discount, $\hat{X}(p,i,j)$ is a local estimate of extra switches that would be induced to keep the span on $e_j$ (computed from recent assignments and $\mathcal{S}$), and $\alpha>0$ is a discount factor.

\noindent\textbf{Joint Greedy Scoring.}
We define a greedy scoring function that evaluates each operator-engine pair by balancing execution latency, pattern credit, and switching overhead to select the locally optimal inference engine at each step.
For the first operator $o_1$, we assign it to the engine with the shortest execution time, denoted as $e_c$ (\ie, the current inference engine). Then, for each subsequent operator $o_i$ in the pretrained model, we compute the \textit{\textbf{marginal cost}} when assigning $o_i$ to each compatible engine $e_j$, considering the three constraints:
\begin{equation}
\label{eq:greedy_score}
\textbf{MC}(i,j)=\underbrace{\mathcal{T}[i,j]}_\text{latency}-\underbrace{\lambda_P\cdot\hat{\Delta}_P(i,j)}_\text{pattern credit} +\underbrace{\lambda_S\cdot\mathbbm{1}[e_j\neq e_c]\cdot \mathcal{S}[c,j]}_\text{switch penalty}
\end{equation}
where $\lambda_S$ and $\lambda_P$ are two weights. We then pick the engine $e_{j^*}$ that minimizes $\textbf{MC}(i,j)$, tie-breaking in favor of the current engine.

\noindent\textbf{Bounded Backtracking.}
Greedy decisions may become trapped in local optima, blocking the discovery of high-value patterns. Therefore, we design a \textit{bounded backtracking} mechanism that selectively reverts a limited number of recent engine assignments to recover potential optimizable patterns. Specifically, the algorithm records a short history of recent decisions, including operator indices, assigned engines, and marginal costs. 
After each assignment, \project evaluates if reverting a recent switch could unlock a high-value pattern in $\text{completions}_j(t,w)$ within a bounded window $t\in[i-B+1,\cdots,i]$. If the potential savings exceed a regret threshold $\rho$, \ie, fraction of the recent window cost, \project rolls back to the corresponding decision, replaces the engine assignment with the optimal alternative, and replays greedily forward.

\noindent\textbf{Complexity Analysis.}
In conventional brute-force search-based methods, each of the $n$ operators in the pretrained model has $k$ possible engine selections, resulting in $O(k^n)$ distinct operator-engine combinations, which is highly inefficient. In contrast, our greedy traversal sequentially evaluates each operator once, considering at most $W$ pattern completions within a fixed lookahead window $w$. Therefore, the per-operator computational cost is $O(kW)$, and the total complexity is $O(nkW)$. Since both $W$ and the bounded backtracking depth $B$ are small constants in practice, the algorithm achieves near-linear time complexity with respect to $n$. 

\section{Evaluation}

\begin{table}[t]
\centering
\caption{Detailed information of the embedded devices.}
\label{tb:edge_device_information}
\begin{tabular}{ccccc}
\toprule[1pt]
Type                         & Device         & RAM   & VRAM & Storage \\ \toprule[1pt]
\multirow{3}{*}{\makecell{Embedded\\Device}} & Raspberry Pi 5 & 8GB   & -    & 32GB      \\
                             & Jetson Nano    & 4GB   & 4GB  & 64GB      \\
                             & IBOX-606 mini PC    & 32GB  & 12GB & 256GB     \\ \hline
Edge Server                      & Supermicro X11SCA-F  & 32GB  & 16GB  & 1T        \\ \bottomrule[1pt]
\end{tabular}
\end{table}

We conduct comprehensive and extensive evaluations to answer the following four research questions:

\begin{itemize}[leftmargin=9pt]
    \item \textbf{RQ1}: How does \project perform overall in terms of deployment success rate and the real-time performance?
    \item \textbf{RQ2}: How efficient is \project against baselines?
    \item \textbf{RQ3}: How does each component contribute to \project?
    \item \textbf{RQ4}: What are end users' experiences with \project?
\end{itemize}

\subsection{Implementation}
\label{sec:setup}
\noindent\textbf{Hardware.}
We implement \project on an edge server and deploy various models on 3 embedded devices: a Raspberry Pi, a Jetson Nano board, and an edge mini PC. These devices are connected to a router within a local area network. We use CPU runtimes for models deployed on the Raspberry Pi and the PC, and GPU runtimes for those executed on the Jetson Nano and the PC. Table~\ref{tb:edge_device_information} details the device configurations.

\noindent\textbf{Software.}
We implement \project with 7,188 lines of Python code using LangChain \cite{Chase2022LangChain}. We use Tavily \cite{Asher2022tavily} as the search engine and Chroma \cite{Bashir2022chroma} as the knowledge database. We develop a communication interface for \project to remotely access and control target embedded devices. GPT-4o \cite{hurst2024gpt} serves as the backend LLM of \project, with text-embedding-ada-002 \cite{openai2022textembeddingada} for text embedding generation. Note that we find that other LLMs (including open-sourced) can also accurately check compatibility and detect optimizable patterns.

\subsection{Evaluation Protocols}
We use 150 AI models for comprehensive evaluations and 3 embedded AI applications for case studies. We also conduct a user study to examine the \textit{generalizability} of \project, where we invite users to propose improvisational requirements.

\noindent\textbf{AI Models.}
As mentioned in \S~\ref{sec:2.1}, we download 150 pretrained AI models from Hugging Face based on different model architectures, inference tasks, model sizes, and model formats. Detailed information is shown in Table~\ref{tab:model_information}.

\noindent\textbf{Embedded AI Applications.}
\textit{Based on data modality, model structure, and device heterogeneity \cite{didar2022ear, liu2022deepgps, li2020wihf}, we select three representative applications:}
1) \textbf{Image Recognition (IR)} enables real-time analysis of \textit{visual data} \cite{wang2022leaf+} in scenarios like autonomous driving \cite{he2023vi, khan2024vrf, shi2024soar}. We select \textit{CNN}-based ResNet-152 \cite{he2016deep}, instruct \project to deploy it on a \textit{Raspberry Pi}, and test it on a subset of the ImageNet dataset \cite{deng2009imagenet} with 100,000 RGB images in 1,000 classes. 2) \textbf{Speech Sentiment Analysis (SSA)} analyzes \textit{audio data} to infer its internal emotional tones, fostering applications like smart voice assistants. We select the fine-tuned \textit{CNN+Transformer}-based Whisper model \cite{whisper_fine_tuned}, prompt \project to deploy it on a \textit{Jetson Nano} board, and assess it using TESS \cite{SP2/E8H2MF_2020} with 2,800 audio samples in seven emotion types. 3) \textbf{Vision-Language Understanding (VLU)} leverages \textit{Vision-Language Models} (VLMs) to interpret diverse images, enabling applications such as visually impaired assistants. We select the multimodal \textit{Transformer}-based DeepSeek-VL-1.3b \cite{lu2024deepseek} as the VLM, request \project to deploy it on the \textit{edge mini PC}, and evaluate it on MMMU \cite{yue2024mmmu}, comprising 11.5K image Q\&A tasks covering six core disciplines (art \& design, business, science, medicine \& healthcare, humanities, and technology \& engineering). 
For all the models, we manually convert them into the four model types (PyTorch \cite{paszke2019pytorch}, ONNX \cite{onnx}, TensorFlow \cite{abadi2016tensorflow}, and Keras \cite{keras2025}) for deployment, respectively. We also ensure that each model is affordable by the resource-constrained embedded devices. \textit{Note that the fine-tuned Whisper model and the VLM use certain operators (\eg, \texttt{LayerNormalization}, \texttt{FusedConv}) that are not fully supported by any single inference engine.}

\begin{figure*}[t]
    \centering
    \subfigure[Deployment success rate]{
        \includegraphics[width=0.225\textwidth]{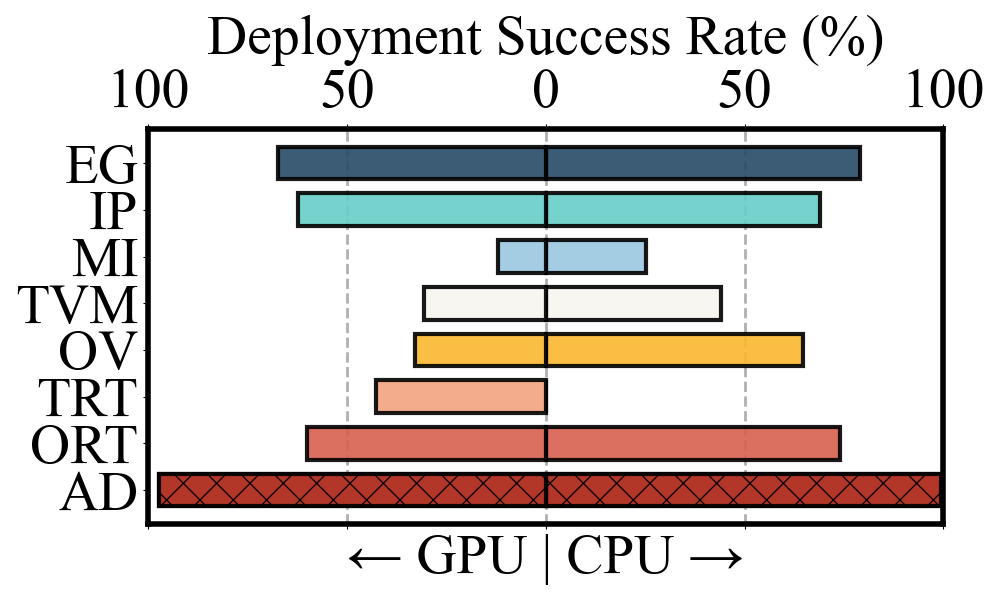}
        \label{fig:pretrained_model_deployment_success_rate}
    }
    \subfigure[Inference latency]{
        \includegraphics[width=0.225\textwidth]{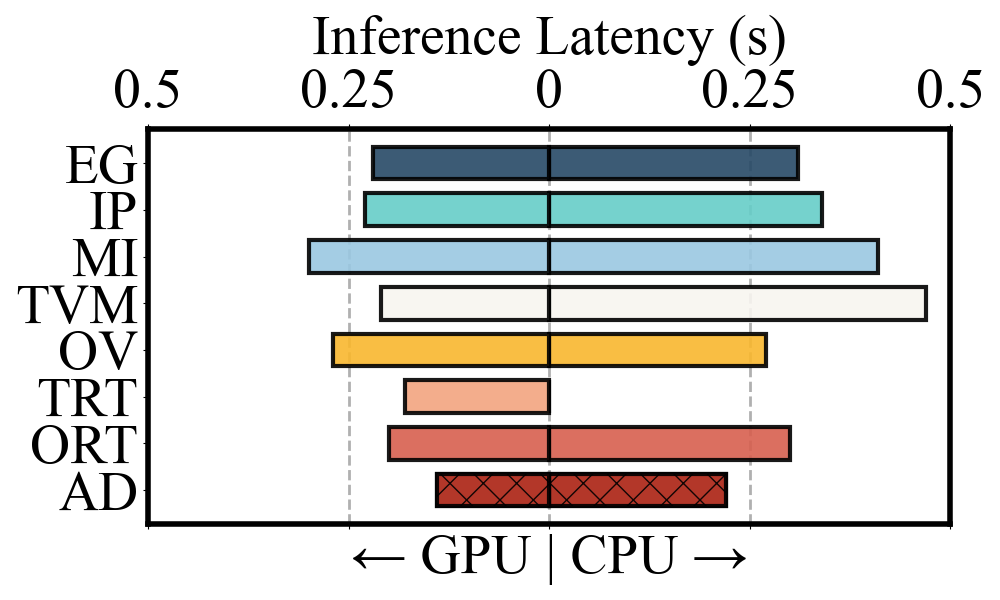}
        \label{fig:pretrained_model_inference_latency}
    }
    \centering
    \subfigure[Resource Consumption]{
        \includegraphics[width=0.225\textwidth]{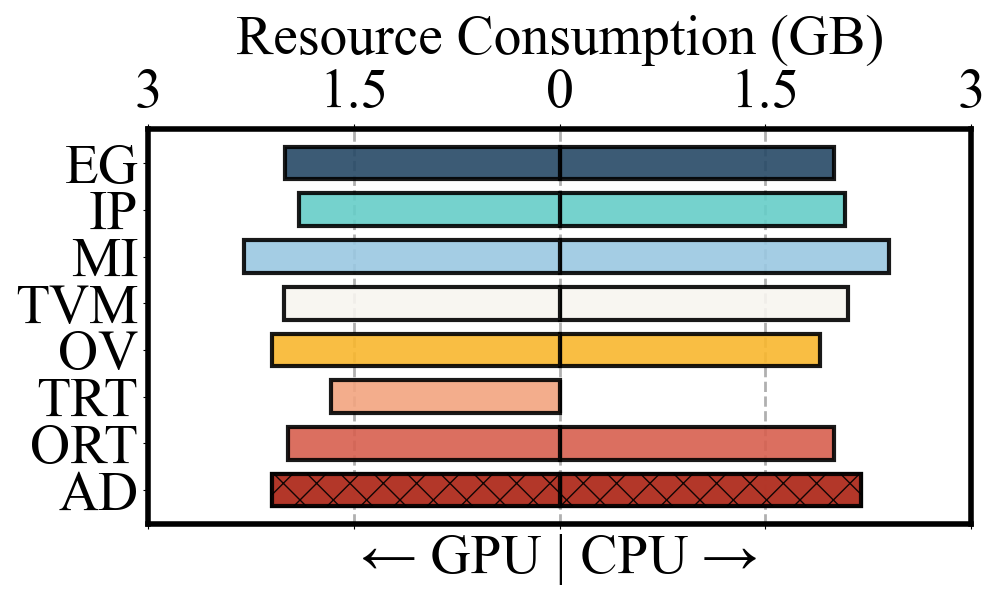}
        \label{fig:pretrained_model_resource_consumption}
    }
    \subfigure[Task accuracy]{
        \includegraphics[width=0.225\textwidth]{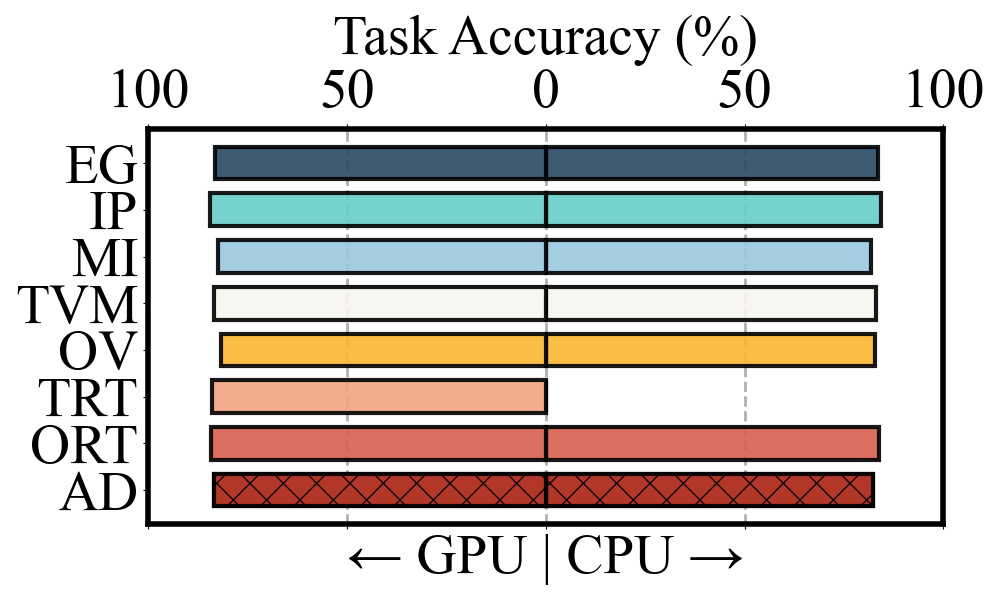}
        \label{fig:pretrained_model_task_accuracy}
    }
    \caption{Evaluation results on the 150 open-source models (Left: GPU runtime; Right: CPU runtime; Labels from bottom to top: AD -- \project, ORT -- ONNX Runtime, TRT -- TensorRT, OV -- OpenVINO, MI -- MLIR, IP -- IoTPilot, EG -- EmbedGenius).}
    \label{fig:pretrained_model_evaluation}
\end{figure*}

\begin{figure*}[t]
    \centering
    \subfigure[Wall-clock time]{
        \includegraphics[width=0.225\textwidth]{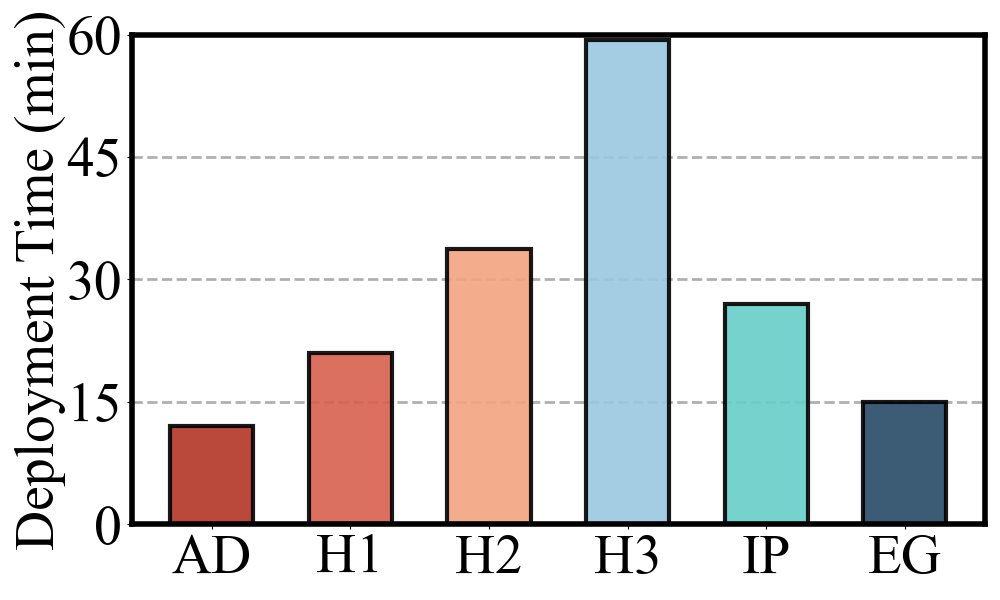}
        \label{fig:image_recognition_resource_consumption}
    }
    \centering
    \subfigure[Inference latency]{
        \includegraphics[width=0.225\textwidth]{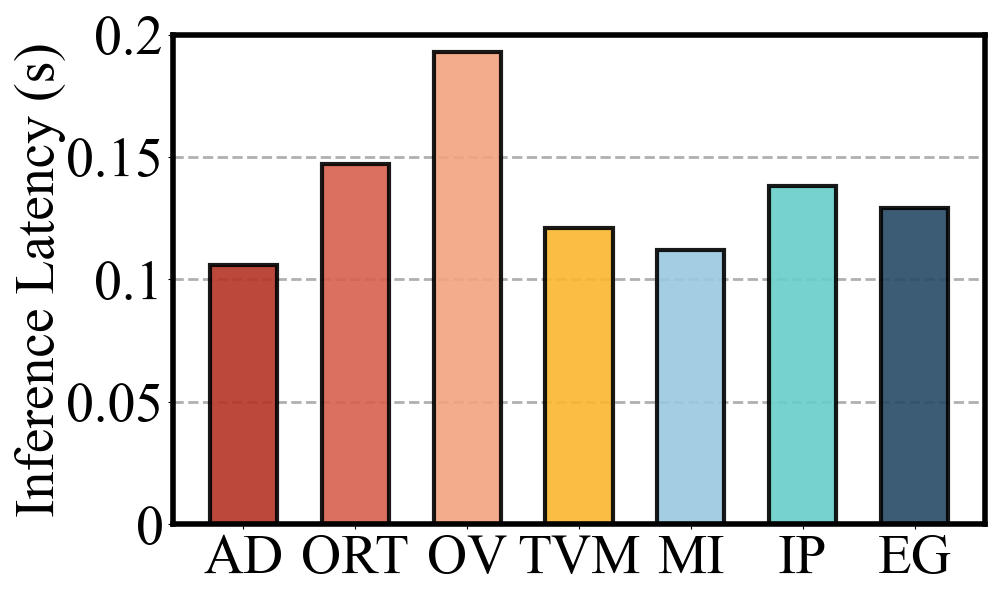}
        \label{fig:image_recognition_task_accuracy}
    }
    \centering
    \subfigure[Resource consumption]{
        \includegraphics[width=0.225\textwidth]{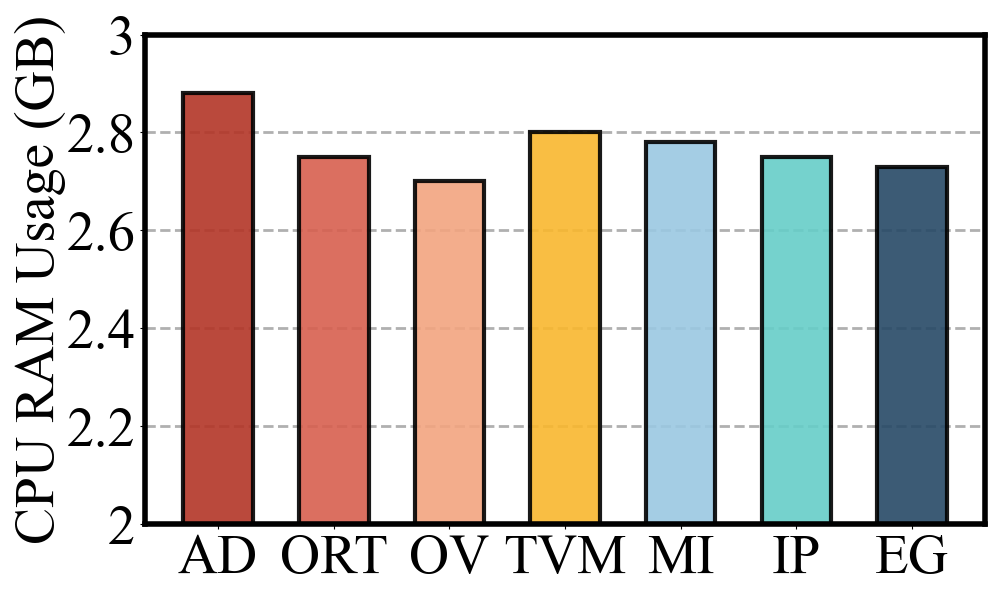}
        \label{fig:image_recognition_realtime_performance}
    }
    \centering
    \subfigure[Classification accuracy]{
        \includegraphics[width=0.225\textwidth]{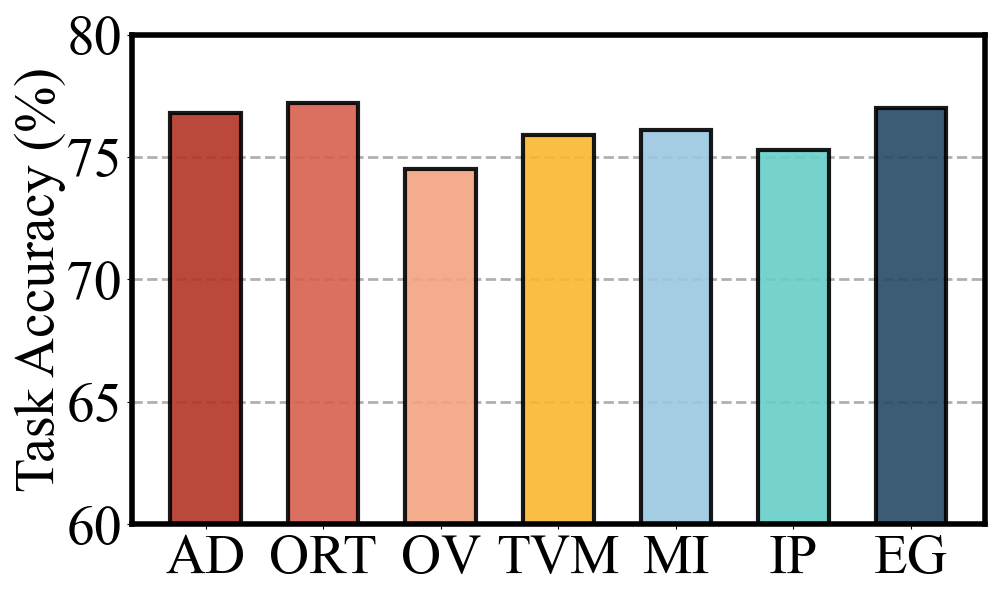}
        \label{fig:image_recognition_system_profile}
    }
    \caption{Evaluation results for image recognition (AD -- \project, H1 -- human group 1, H2 -- human group 2, H3 -- human group 3).}
    \label{fig:image_recognition}
\end{figure*}

\subsection{Metrics}
\label{sec:metrics}
To evaluate \project, we adopt two metrics:
1) \textbf{Deployment success rate.} To assess the efficacy of \project, we record the \textit{proportion} of models that can be successfully deployed and executed on the target device.
2) \textbf{Wall-clock time.} To measure the efficiency of \project, we record the \textit{time} required from the moment a user specifies a model to its successful deployment.
Furthermore, to assess the real-time performance of the deployed models, we adopt three types of metrics:
1) \textbf{Inference latency.} We measure the \textit{time} required to produce an inference result.
2) \textbf{Resource consumptions}. We measure the \textit{CPU RAM usage} and \textit{GPU VRAM usage} during model execution.
3) \textbf{Task Accuracy}. For IR and SSA, we record the \textit{classification accuracy} to assess how effectively the on-device model recognizes objects from input images or identifies emotions from audio data. For VLU, we measure the \textit{micro-averaged accuracy} as defined by the MMMU benchmark.

\subsection{Baselines}
\label{sec:baseline}
To the best of our knowledge, no existing system in the literature can automate model deployment for heterogeneous embedded devices. Thus, we consider three baseline types:

\begin{itemize}[leftmargin=8pt]
    \item \textbf{SOTA Inference Engines}: ONNX Runtime \cite{onnxruntime}, TensorRT \cite{tensorrt}, OpenVINO \cite{openvino}, TVM \cite{chen2018tvm}, and MLIR \cite{jin2020compiling}. Note that we manually register unsupported operators into these inference engines only for evaluating real-time performance.
    \item \textbf{Human}\footnote{All human evaluations were approved by our institution's ethics review.}. We invite 15 developers and evenly divide them into three groups based on their self-assessed development experience and expertise. \textbf{Human Group 1 (H1)} are experts with extensive experience in deploying AI models on various embedded devices. \textbf{Human Group 2 (H2)} are semi-experts who only have extensive experience in training AI models but with basic knowledge about embedded devices and model deployment. \textbf{Human Group 3 (H3)} are non-experts who have limited knowledge of AI models and embedded devices with little practical experience. \textbf{Note that the users are permitted to freely use any tools (\eg, AI assistants).}
    \item \textbf{Coding Agents.} We select two SOTA coding agents tailored for embedded application development: IoTPilot \cite{gong2025programming} and EmbedGenius \cite{yang2024embedgenius}. We prompt each agent to synthesize a program for on-device model deployment and inference.
\end{itemize}

\subsection{Comprehensive Model Evaluation (RQ1)}
\label{sec:comprehensive_evaluation}
We first instruct \project to deploy the 150 models across the three embedded devices and record the deployment success rate, the average inference latency, resource consumption, and task accuracy. As shown in Fig.~\ref{fig:pretrained_model_evaluation}, we find:

\noindent\textbf{\ding{182} \project achieves a near-100\% success rate, significantly surpassing the baselines.}
This is because \project analyzes operator-engine compatibility to ensure that every model operator is supported on a specific engine. The only failure case occurs with the "webpage\_element\_detection" model \cite{deprecated_operator}, as it uses the \texttt{Upsample} operator, which was deprecated by the installed engine (ONNX Runtime) since version 10 in favor of \texttt{Resize}.
In contrast, single-engine-based methods fail to deploy at least 25.3\% of the models. Similarly, coding agents are unaware of the \textit{model-engine mismatch} and tend to randomly select a single engine for on-device inference.

\noindent\textbf{\ding{183} \project achieves 12.9\% lower inference latency.} The underlying reason is that \project integrates multiple engines and organically harnesses their internal operator optimization methods for more efficient cross-engine inference. In addition, our greedy algorithm facilitates achieving an optimal balance among ensuring operator-engine compatibility, preserving optimizable patterns, and avoiding frequent context switching.
On the contrary, coding agents randomly select a compatible engine for on-device inference, indicating that even with manually registered operators, adhering to a single engine may still lead to suboptimal inference latency.

\noindent\textbf{\ding{184} \project maintains real-time performance comparable to the baselines.} Although \project simultaneously hosts multiple engines at runtime, its memory consumption is only slightly more than that of the baselines (just over 200 MB). This increase remains acceptable in light of the model size \cite{cai2025ubiquitous}. Moreover, \project achieves an average task accuracy on par with that of the baselines.

\begin{figure*}[t]
    \centering
    \subfigure[Wall-clock time]{
        \includegraphics[width=0.225\textwidth]{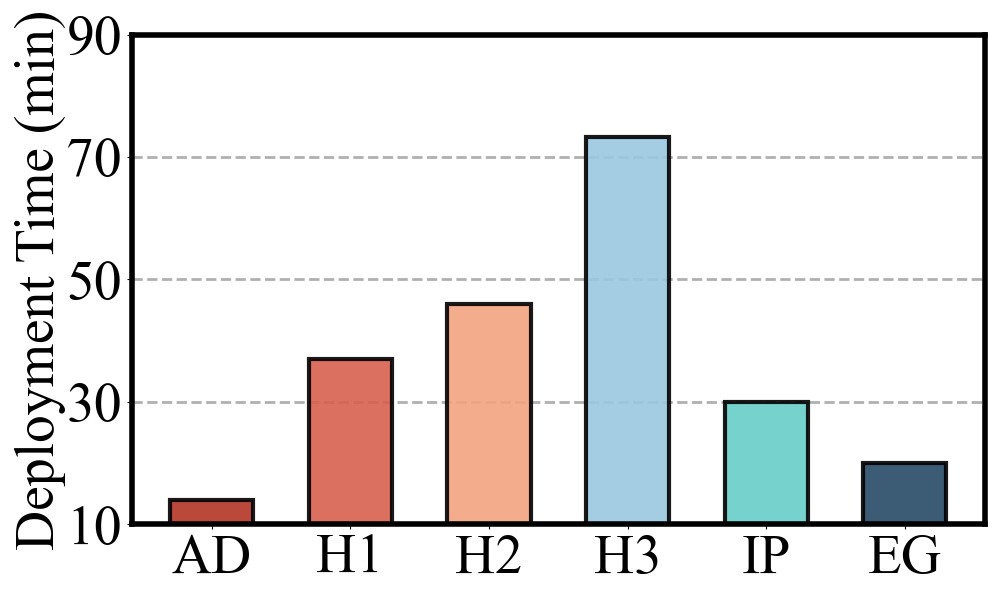}
        \label{fig:sentiment_analysis_resource_consumption}
    }
    \centering
    \subfigure[Inference latency]{
        \includegraphics[width=0.225\textwidth]{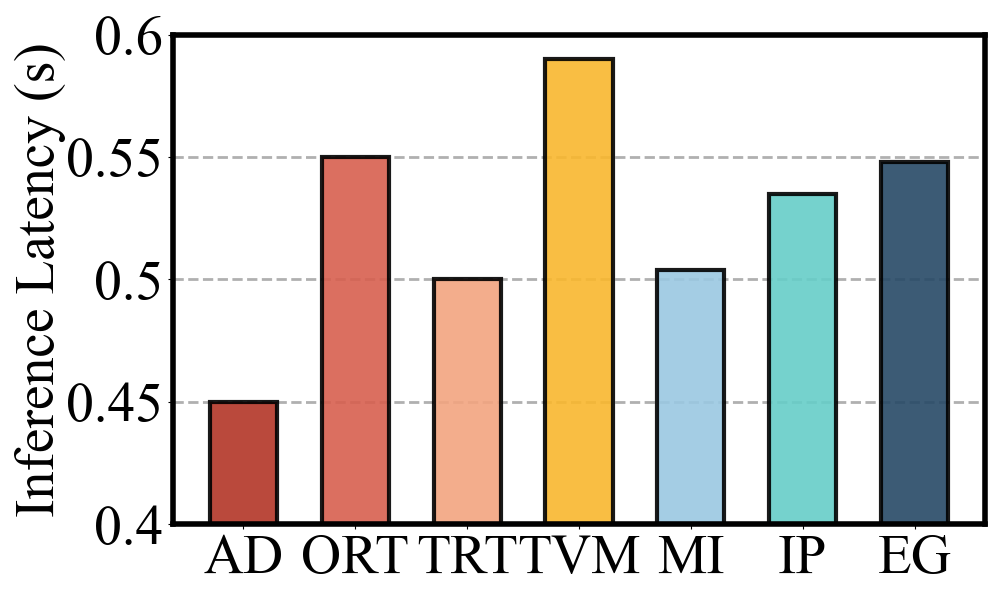}
        \label{fig:sentiment_analysis_task_accuracy}
    }
    \centering
    \subfigure[Resource consumption]{
        \includegraphics[width=0.225\textwidth]{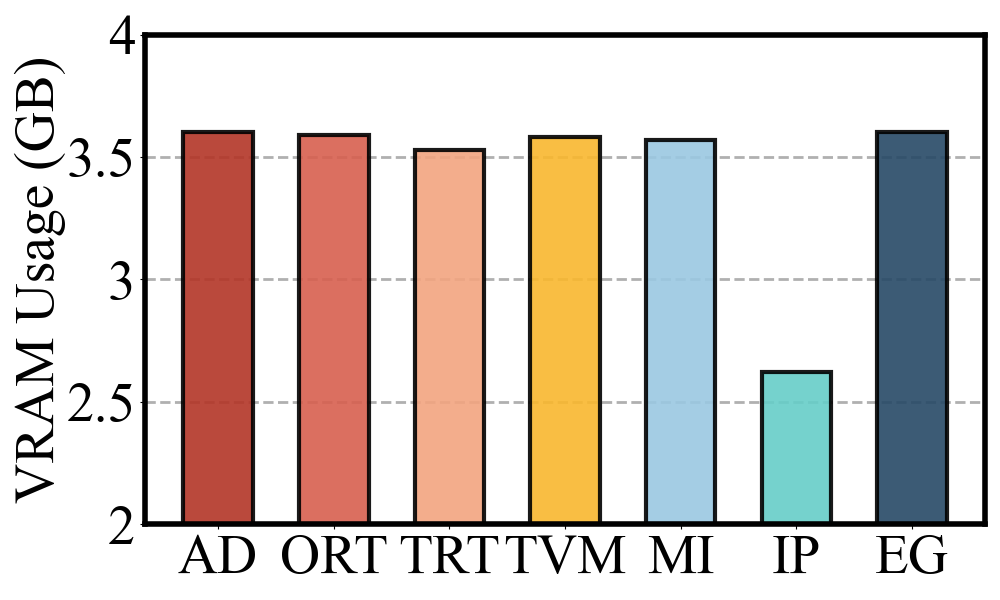}
        \label{fig:sentiment_analysis_realtime_performance}
    }
    \centering
    \subfigure[Classification accuracy]{
        \includegraphics[width=0.225\textwidth]{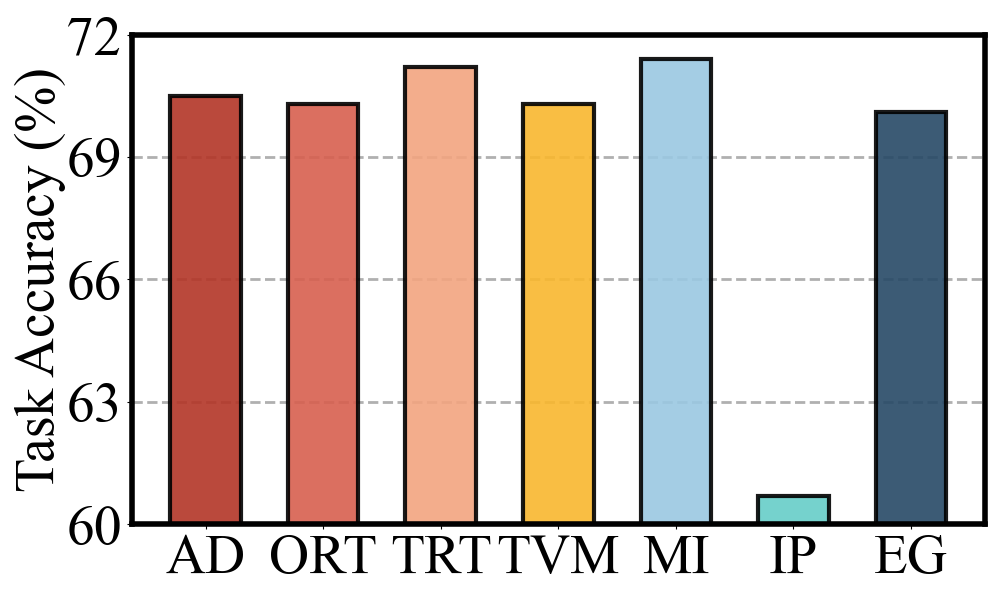}
        \label{fig:sentiment_analysis_system_profile}
    }
    \caption{Evaluation results for speech sentiment analysis (SSA).}
    \label{fig:sentiment_analysis_overall}
\end{figure*}

\begin{figure*}[t]
    \centering
    \subfigure[Wall-clock time]{
        \includegraphics[width=0.225\textwidth]{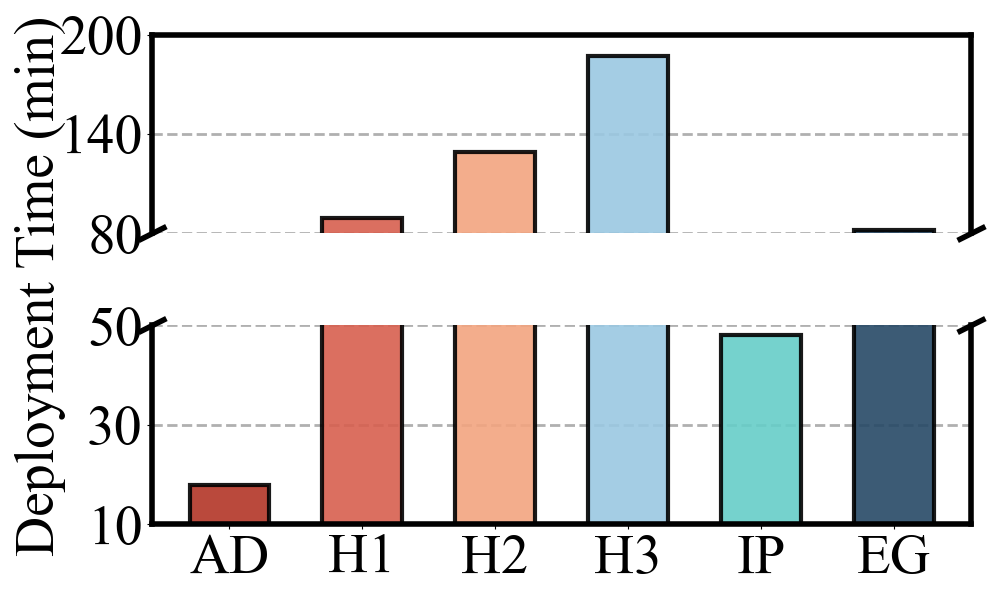}
        \label{fig:vlu_system_profile}
    }
    \centering
    \subfigure[Inference latency]{
        \includegraphics[width=0.225\textwidth]{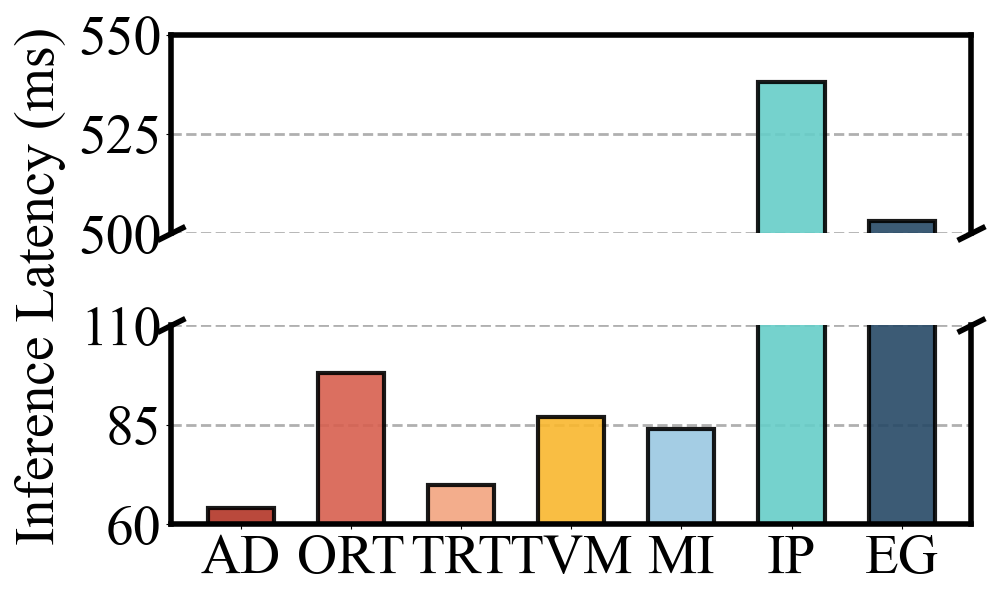}
        \label{fig:vlu_resource_consumption}
    }
    \centering
    \subfigure[Resource consumption]{
        \includegraphics[width=0.225\textwidth]{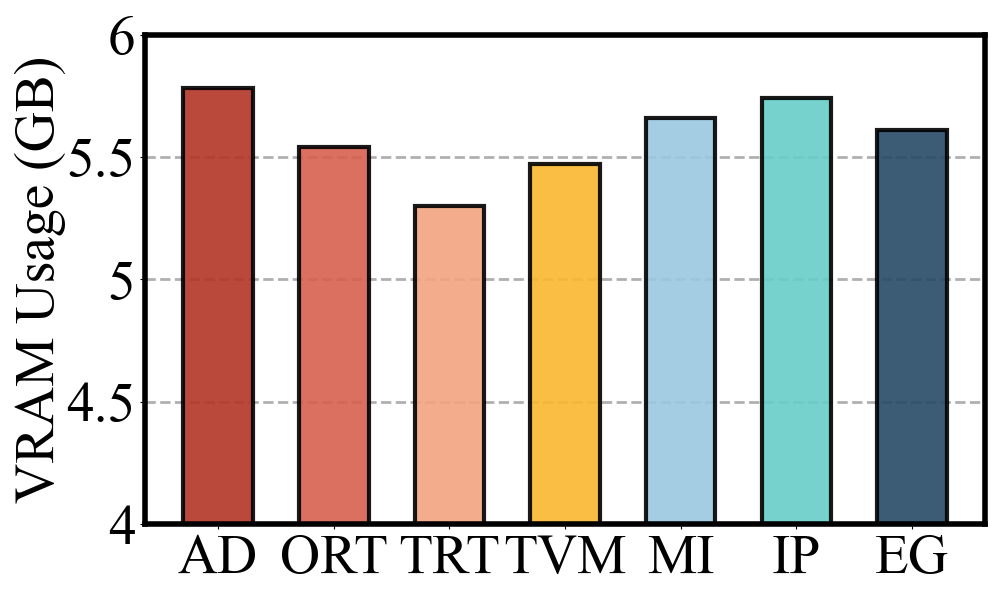}
        \label{fig:vlu_task_accuracy}
    }
    \centering
    \subfigure[Micro-averaged accuracy]{
        \includegraphics[width=0.225\textwidth]{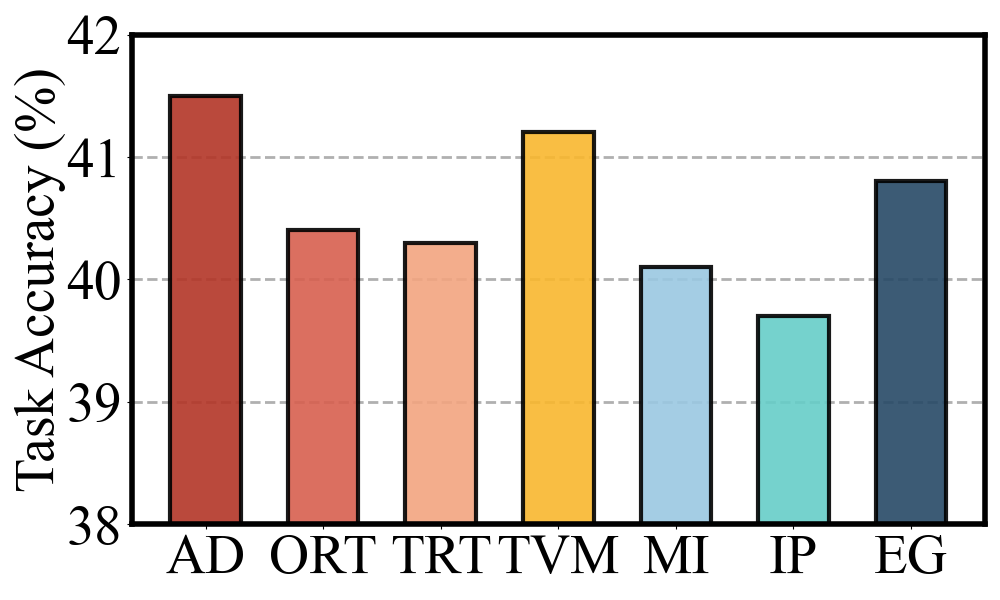}
        \label{fig:vlu_realtime_performance}
    }
    \caption{Evaluation results for vision-language understanding (VLU).}
    \label{fig:vision_language_understanding_overall}
\end{figure*}

These results indicate that \project can address the \textit{model-engine mismatch} by using multiple engines to collectively support a diverse set of operators, meanwhile reducing inference latency and maintaining comparable real-time performance.

\subsection{Case Study (RQ2)}
\label{sec:case_study}
\noindent\textbf{Image Recognition (IR)}.
We propose deploying the ResNet-152 model on a Raspberry Pi and repeating it 20 times to avoid randomness. From Fig.~\ref{fig:image_recognition}, we see that \project significantly reduces the time (only 12 minutes) required for model deployment. In contrast, humans need substantially 79.3\% more time even when they can resort to LLMs' assistance. Additionally, coding agents spend over 15 minutes iteratively refining the generated code to ensure that it is executable for model deployment. These results highlight the effectiveness of \project in translating user requirements to executable, on-device models for efficient inference. Moreover, \project achieves lower inference latency than the baselines, with an average reduction of around 21.9\%. This performance gap widens (Fig.~\ref{fig:sentiment_analysis_overall} and Fig.~\ref{fig:vision_language_understanding_overall}) as the model becomes more complex and includes diverse unsupported or developer-customized operators. The underlying reason is that the \textit{structure-aware pattern detector} identifies optimizable patterns that are exploited during cross-engine model inference, thereby reducing overall latency. Lastly, \project consumes around 220 MB more memory than the baselines while maintaining comparable task accuracy.

\noindent\textbf{Speech Sentiment Analysis (SSA)}.
Fig.~\ref{fig:sentiment_analysis_overall} shows the evaluation results of the deployed Whisper model. Since this model is more complex and includes more unsupported operators, humans require significantly longer deployment times, with non-experts taking up to 70 minutes. In contrast, LLM-assisted systems (\project, IoTPilot, and EmbedGenius) spend substantially less time on deployment, benefiting from the automated workflows of AI agents. Notably, \project consumes nearly half the deployment time of IoTPilot and EmbedGenius. This improvement arises because the inference process is entirely performed via our efficient \textit{greedy cross-engine inference algorithm}, whereas agents are used solely for operator analysis. This reduces overall deployment time compared with the other two systems, which rely entirely on agents for deployment code synthesis and iterative refinement.

Interestingly, we found that the IoTPilot-deployed model consumes less memory but attains significantly lower accuracy than the others. Further investigation reveals that IoTPilot detects that some operators cannot be executed by any inference engine and generates code to remove them directly. Consequently, the resulting model becomes smaller and consumes less memory but exhibits lower accuracy. Moreover, among the baselines, TensorRT achieves the lowest inference latency of 0.5 ms. This is because TensorRT, developed by NVIDIA, is highly optimized for NVIDIA hardware, \ie, Jetson Nano, and its corresponding runtime environment.

\noindent\textbf{Vision Language Understanding (VLU)}.
Fig.~\ref{fig:vision_language_understanding_overall} shows the evaluation results of the deployed VLU model. We observe that as the model size increases (the Whisper model contains 0.6B parameters, whereas the VLU model has 1.3B parameters), the efficiency of \project becomes increasingly evident, with the wall-clock deployment time remaining around 15 minutes. Moreover, the time consumption of agent-based systems increases significantly because they are unaware of the \textit{model-engine mismatch} issue and repeatedly modify the model deployment code without clear guidance. As a result, they fall back to CPU runtimes for model inference, leading to substantially longer execution times (exceeding 500 ms). \project, however, can retain comparable real-time performance in terms of both resource consumption and task accuracy.

\subsection{Ablation Study (RQ3)}
We conduct ablation studies to evaluate the functionality of each technical module. For demonstration purposes, we use SSA as an example, though similar phenomena are also observed in the other two embedded applications.

\begin{figure}[t]
    \centering
    \subfigure[Ablation on operator information]{
        \includegraphics[width=0.225\textwidth]{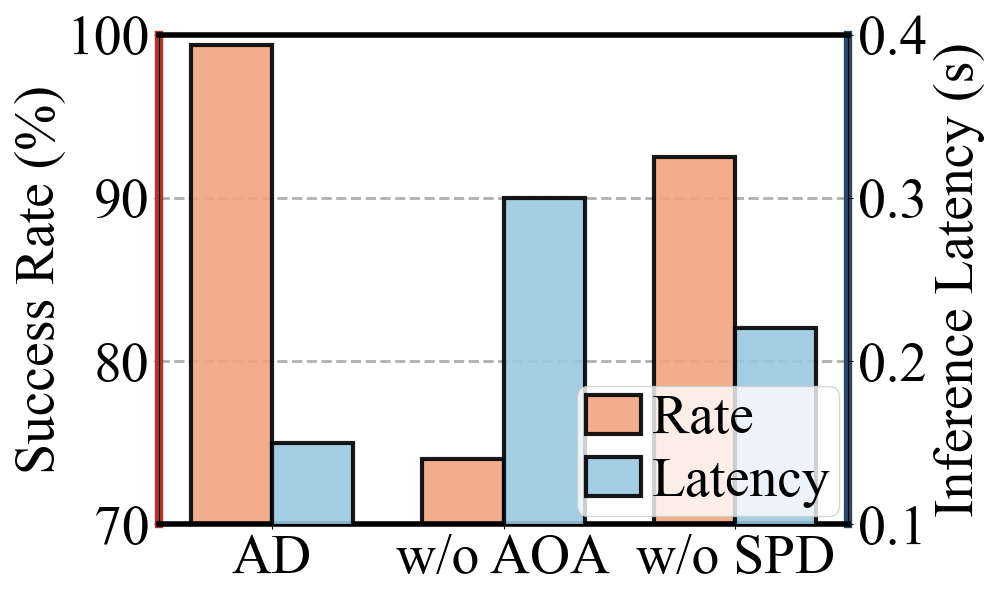}
        \label{fig:ablation_operator}
    }
    \centering
    \subfigure[Ablation on our greedy algorithm]{
        \includegraphics[width=0.225\textwidth]{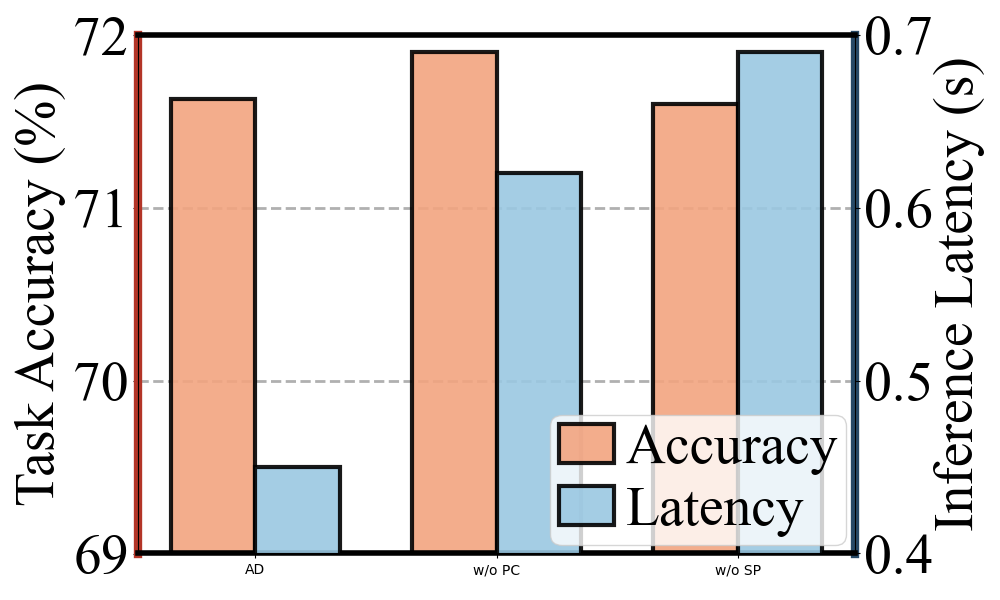}
        \label{fig:ablation_algorithm}
    }
    \caption{Ablation study on SSA (AOA: Agent-Based Operator Analyzer, SPD: Structure-Aware Pattern Detector, PC: pattern credit, SP: switching penalty).}
\end{figure}

\noindent\textbf{Operator Information}.
To evaluate the impact of the retrieved operator information, we test three ablation settings: 1) \project, 2) \project without the operator analyzer, and 3) \project without the pattern detector. We report the average deployment success rate and inference latency in Fig.~\ref{fig:ablation_operator}. We find that removing the operator analyzer results in a substantial drop in deployment success rate, as it provides critical compatibility information. Without this knowledge, \project cannot assign each model partition to appropriate engines and falls back to inefficient CPU runtimes. Moreover, disabling the pattern detector causes a dramatic increase in inference latency, as optimizable patterns may be discarded.

\noindent\textbf{Greedy Algorithm}.
To investigate the role of different factors in our greedy algorithm when calculating the \textit{marginal cost} in Eq.~\ref{eq:greedy_score}, we consider three ablation cases: 1) the full \project, 2) \project without the pattern credit term, and 3) \project without the switch penalty term. We present the inference latency and task accuracy of the deployed model in Fig.~\ref{fig:ablation_algorithm}. 
We can see that model accuracy remains largely stable across all settings, as the model parameters are unchanged. Nonetheless, both factors significantly affect inference latency, which increases by 1.5x when optimizable patterns are not preserved and nearly doubles when ignoring engine switching.

\subsection{User Study (RQ4)}
\label{sec:user_study}
To test the utility, overall user satisfaction, and generalizability, we conduct a user study with 10 new expert users and 10 semi-expert users. Experts have rich experience in inference engines and have developed multiple embedded applications, while semi-experts are proficient in model training but have only basic knowledge of embedded devices. 
Table~\ref{tab:user_information} lists the detailed information of the participants. \textit{To evaluate generalizability, participants are explicitly asked to freely express their requirements for deploying diverse AI models.}

\noindent\textbf{Metrics}.
We ask users to rate \project based on: 
1) \textit{Real-time performance} \textbf{(RTP)} evaluates the overall performance of the deployed model using private test data on the target device, including task accuracy and resource consumption; 
2) \textit{Model inference efficiency} \textbf{(MIE)} measures how quickly a model can produce an inference result; 
3) \textit{Deployment efficiency} \textbf{(DE)} assesses how efficiently \project deploys the user-specified model; 
4) \textit{User satisfaction} \textbf{(US)} captures users' overall experience with \project during usage. All metrics are rated on a scale from 1 (not at all) to 5 (completely).

\begin{figure}[t]
    \centering
    \subfigure[Overall performance]{
        \includegraphics[width=0.225\textwidth]{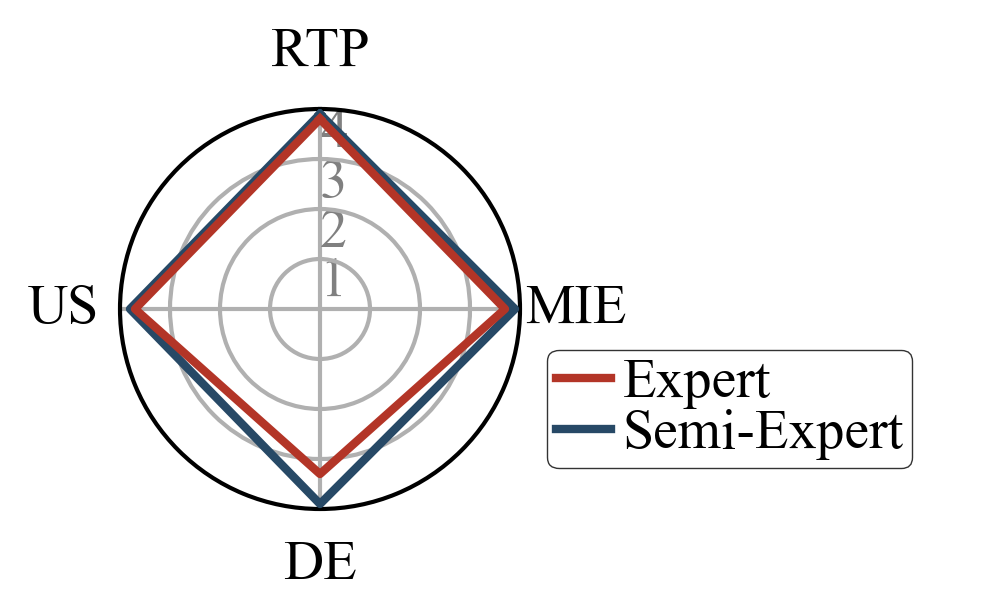}
        \label{fig:user_study_overall_performance}
    }
    \centering
    \subfigure[Long-term evaluation]{
        \includegraphics[width=0.225\textwidth]{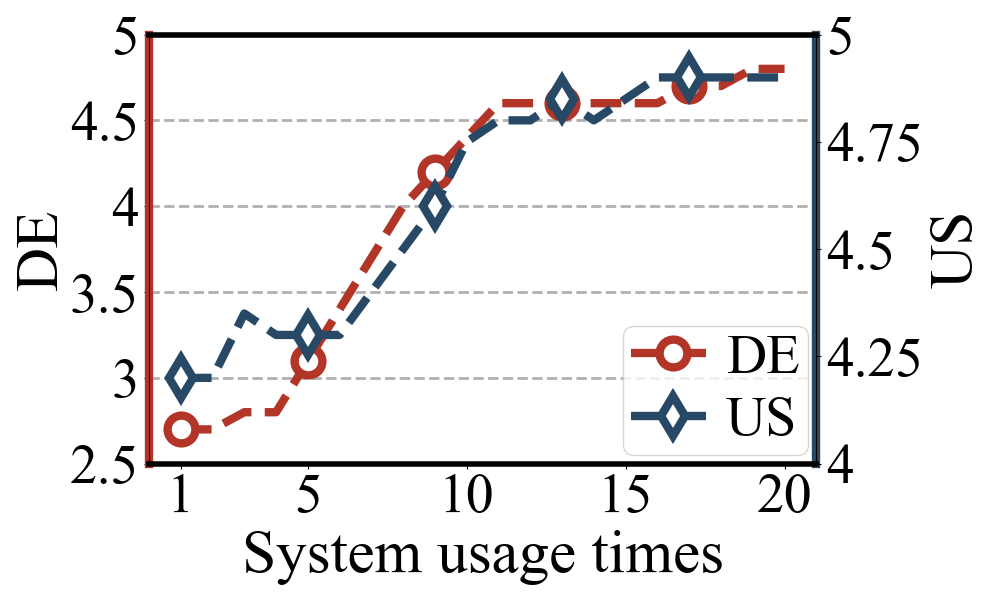}
        \label{fig:user_study_long_term}
    }
    \caption{Evaluation results of the user study.}
\end{figure}

\noindent\textbf{Overall Performance}.
As shown in Fig.~\ref{fig:user_study_overall_performance}, both experts and semi-experts give high ratings (4.6$\uparrow$) for \project across RTP, MIE, and US. However, semi-experts tend to rate higher scores than experts for DE. 
This discrepancy stems from the semi-experts' limited domain knowledge of embedded model deployment, diverse inference engines, and execution configurations tailored for heterogeneous embedded devices. As a result, they are more likely to rate higher on deployment efficiency, since \project provides an end-to-end solution from user-specified models to on-device efficient inference across various embedded devices. \textit{Such results exhibit \project's high generalizability in deploying various models to heterogeneous embedded devices with enhanced user experience.}

\begin{table}[t]
\centering
\scriptsize
\caption{Participant information of the user study (N=20)}
\label{tab:user_information}
\begin{tabular}{ll}
\toprule[1pt]
\textbf{Category}                             & \textbf{Background Information}                                                                 \\ \toprule[1pt]
\textbf{Gender}                               & Female (45\%), Male (40\%), Prefer not to say (15\%)\\ 
\textbf{Age}                                  & Under 18 (5\%), 18-30 (75\%), 30-39 (10\%), 40 and older (10\%)           \\ 
\textbf{Education}                      & Bachelor (5\%), Master (20\%), Doctoral (70\%), Others (5\%) \\ 
\textbf{English}     & Beginner (5\%), Intermediate (20\%), Advanced (65\%), Fluent (10\%)                              \\ 
\textbf{Expertise} & Expert (50\%), Semi-expert (50\%)               \\ \bottomrule[1pt]
\end{tabular}
\end{table}

\noindent\textbf{Long-term Evaluation}.
We further invite experts to join in a long-term evaluation to investigate the impact on DE and US as system utilization increases. Fig.~\ref{fig:user_study_long_term} shows that with increasing user engagement, both DE and US increase, exhibiting a similar growth trend. As system usage time increases, \project accumulates more comprehensive operator-engine compatibility information and optimizable patterns in the local database. Consequently, when new user requests arrive, our greedy algorithm can compute the marginal cost directly based on the database rather than repeatedly querying online sources. The local knowledge base is also continuously updated on a regular basis. As such, the deployment efficiency is enhanced as system utilization increases, and in turn, contributes to higher US scores. \textit{These results demonstrate the outstanding usability and efficiency of \project in long-term use.}

\section{Discussion}
\label{sec:discussion}

\noindent\textbf{Robustness and Reliability}.
\project relies on LLMs, which may hallucinate or produce incorrect intermediate results during multi-step reasoning. To mitigate this issue, \project incorporates Reflexion \cite{shinn2023reflexion}, which reflects on failed attempts and evolves iteratively. The near-100\% deployment success rate (\S~\ref{sec:comprehensive_evaluation}) validates the practical reliability of \project. Moreover, to further enhance the robustness of \project in detecting and recovering from mistakes, we plan to integrate self-reflection techniques like ReAct \cite{yao2023react} as future work.

\noindent\textbf{Generalizability}.
In the user study, we recruited 20 participants with distinct expertise in embedded systems and model deployment. 
Admittedly, recruiting a large cohort of more diverse participants could more comprehensively evaluate both overall and long-term performance.
In order to evaluate external validity (\ie, generalizability to diverse user requirements), we asked the participants to propose improvisational requirements. The evaluation results (\S~\ref{sec:user_study}) demonstrate \project's capability in deploying diverse AI models across heterogeneous embedded devices.

\noindent\textbf{Agent-Assisted Operator Registration and Code Generation.}
As AI agents rapidly progress, one might leverage them to automatically synthesize programs to register all unsupported model operators into inference engines. Though possible, our extensive experiments have demonstrated that sticking to a single inference engine still yields suboptimal inference latency (\S~\ref{sec:comprehensive_evaluation}, \S~\ref{sec:case_study}). Additionally, others may instruct AI agents (\eg, EmbedGenius \cite{yang2024embedgenius}, MapCoder \cite{islam2024mapcoder}) to generate code for cross-engine inference. However, after conducting 100 repeated experiments, we find that only 1\% of the synthesized programs succeed, as these agents are designed for general-purpose programming and lack the domain knowledge required for embedded model deployment.

\noindent\textbf{Error Handling in Agentic Systems.}
In agentic systems, a common challenge is the generation of incorrect intermediate results during multi-step reasoning. These errors can propagate and lead to incorrect final outputs, significantly impacting agents' reliability. To address this, \project incorporates Reflexion \cite{shinn2023reflexion} that enables agents to reflect on failed attempts and iteratively improve. Moreover, to further enhance the robustness of \project in helping agents detect and recover from mistakes during multi-step reasoning, we plan to orthogonally integrate more advanced techniques (\eg, ReAct \cite{yao2023react}) as part of our future work.

\section{Related Work}

\noindent\textbf{Model Deployment on Embedded Devices.}
As embedded devices have constrained resources and computational power, developers typically select an appropriate inference engine to deploy AI models based on specific hardware and runtime environments. Inference engines, effectively model accelerators, incorporate various internal optimization methods to enhance inference efficiency. While existing works \cite{zhao2022edgeadaptor, wang2024failure, xu2024efficient, guo2024resource, 10144399, 10061289, 10.1145/3666025.3699348, wen2023adaptivenet, jeon2023harvnet, 10.1145/3636534.3697447} focus on enhancing model performance across heterogeneous execution environments \cite{jia2022codl, shen2024fedconv}, most of them ignore the \textit{model-engine mismatch} issue. To address this, instead of relying on a single engine, \project strategically partitions models into several segments and leverages multiple engines to execute them alternately, meanwhile reducing overall inference latency.

\noindent\textbf{AI agents.}
AI agents \cite{wu2026large, wen2024autodroid, zhao2025llm, DBLP:conf/mobicom/LeeCLWCKOS24, shen2025autoiot, DBLP:conf/mobisys/WenTP0LCZLLZL25} with various third-party tools (\eg, web search engines).
These agents can be applied to various applications, such as code generation \cite{DBLP:journals/imwut/GaoXLXHD24} and automated testing \cite{tan2025automated}. Furthermore, some studies \cite{huang2023agentcoder, gong2025programming, yang2024embedgenius} construct multiple agents to collaboratively accomplish complex tasks, allowing specialized agents to work together and adapt to dynamic environments efficiently.
However, as demonstrated in \S~\ref{sec:comprehensive_evaluation}, general coding agents are unaware of the \textit{model-engine mismatch} issue and thus struggle to deploy diverse models on heterogeneous embedded devices (only 1\% of success rate). In contrast, \project features specialized design in operator analysis and operator-engine compatibility check, addressing unique technical challenges (\eg, distinct operator names, preserving optimizable patterns) and significantly reducing human effort with enhanced deployment efficiency.


\section{Conclusion}

\project is an end-to-end system for automated AI model deployment on heterogeneous embedded devices. Targeting the \textit{model-engine mismatch} issue, we address three key challenges, substantially improving the efficiency of model deployment and reducing inference latency by strategically coordinating multiple inference engines. In addition, user studies demonstrate \project's generalizability in deploying diverse AI models on heterogeneous embedded devices. We believe \project can unlock the potential to drive the practical deployment of AI models across diverse and distributed embedded devices in real-world everyday applications.


\bibliographystyle{IEEEtran}


\end{document}